\documentclass[10pt,twocolumn,letterpaper]{article}

\usepackage[pagenumbers]{cvpr} 
\usepackage{booktabs}
\usepackage{graphicx}
\usepackage[table]{xcolor}
\usepackage{capt-of}
\definecolor{styleblue}{HTML}{1F77B4}
\definecolor{styleorange}{HTML}{FF7F0E}
\definecolor{stylegreen}{HTML}{2CA02C}
\definecolor{stylered}{HTML}{D62728}
\definecolor{stylepurple}{HTML}{9467BD}
\definecolor{objblue}{RGB}{78,117,163}
\definecolor{timegreen}{RGB}{99,131,63}

\renewcommand{\paragraph}[1]{\vspace{.5em}\noindent\textbf{#1.}}

\usepackage{url}

\usepackage{fix-cm}
\usepackage{amssymb}
\usepackage{mathrsfs}
\usepackage{amsthm}
\usepackage{enumitem}%
\usepackage{graphicx}
\usepackage{wrapfig}%
\usepackage{lipsum}%
\usepackage{float}
\usepackage{placeins}
\usepackage{booktabs}
\usepackage{amsmath}
\usepackage{amsfonts}
\usepackage{nicefrac}
\usepackage{microtype}
\usepackage{xspace}
\usepackage{multirow}
\usepackage{subcaption}%
\usepackage{xspace}
\usepackage{bm}

\newcommand{\methodname}{PhysCast\xspace}
\newcommand{\ours}{\textsc{\methodname}\xspace}

\makeatletter
\patchcmd{\@maketitle}{\vspace*{24pt}}{\vspace*{16pt}}{}{}

\patchcmd{\@maketitle}{\vspace*{12pt}}{\vspace*{2pt}}{}{}
\makeatother

\definecolor{cvprblue}{rgb}{0.21,0.49,0.74}
\usepackage[pagebackref,breaklinks,colorlinks,allcolors=cvprblue]{hyperref}

\def\confName{CVPR}
\def\confYear{2027}

\title{\ours: Accurate and Efficient Neural Simulation for Rigid Bodies}

\author{
Dhrubo Saha \qquad Chuanxia Zheng\\
Physical Vision Group, Nanyang Technological University \\
\href{https://physicalvision.github.io/physcast/}{\texttt{physicalvision.github.io/physcast/}}
}

\begin{document}
\twocolumn[{%
  \renewcommand\twocolumn[1][]{#1}%
  \maketitle
  \begin{center}
    \includegraphics[width=\textwidth]{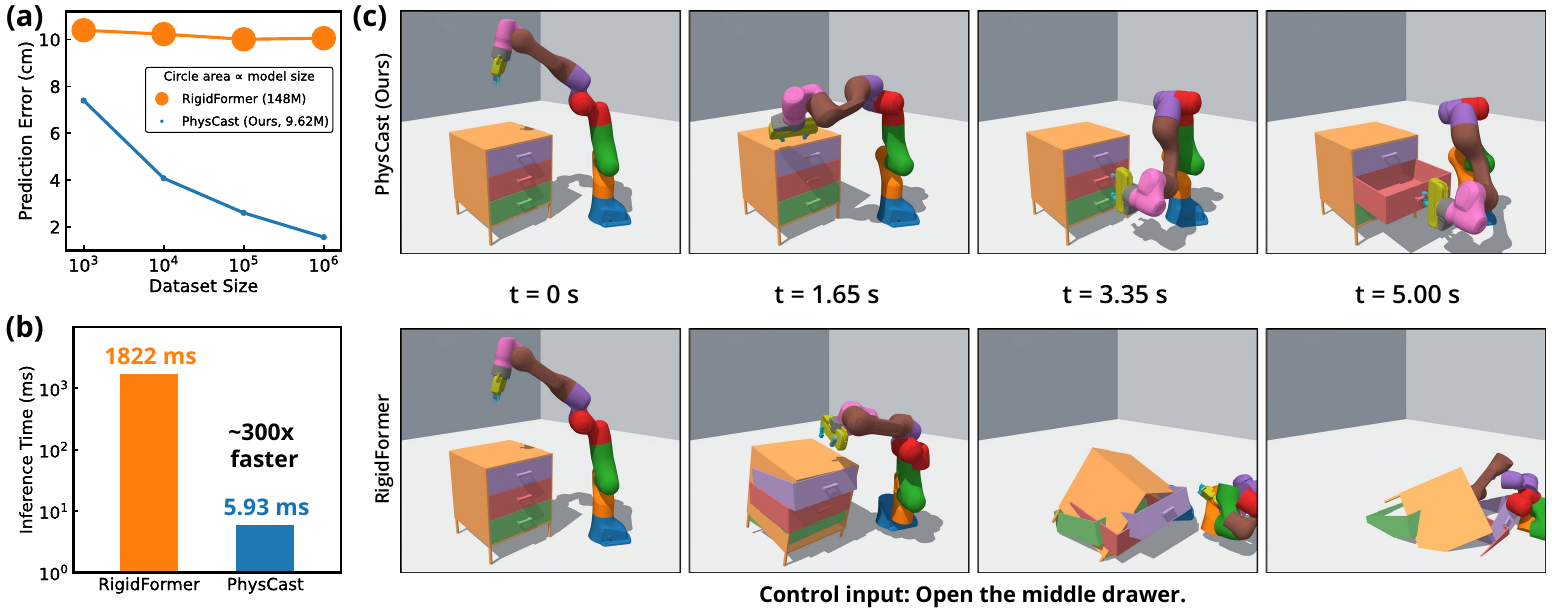}
    \vspace{-2em}
    \captionof{figure}{
    \textbf{\ours performs accurate yet efficient physical simulation of dynamic 3D scenes.}
    \textbf{(a, b)} \textbf{Separate rigid bodies.} Compared with the previous state-of-the-art, RigidFormer~\cite{dou2026rigidformer}, \ours achieves $6.44\times$ lower average error while being ${\sim}15\times$ smaller and ${\sim}300\times$ faster. Our model predicts 100 frames in ${\sim}6$\,ms on a single H200 GPU, making it \textbf{fast enough for real-time applications}.
    Unlike RigidFormer, \ours continues to improve as the training dataset grows. The average error is the error averaged across the four MOVi datasets.
    \textbf{(c)} \textbf{Articulated bodies.} Predictions from \ours and RigidFormer, with each rigid body shown in a different color.
    }
    \label{fig:teaser}
  \end{center}
}]

\begin{abstract}
Neural simulators have emerged as a promising direction for physical AI,
but existing approaches typically predict the motion of dense surface points autoregressively.
In this paper,
we introduce \ours:
a simple, flexible, and general framework for accurate and efficient neural simulation of rigid bodies.
To enforce rigidity,
\ours directly predicts the $\mathrm{SE}(3)$ motion of each object,
so that all of its surface points move together as a coherent whole.
We also predict all future frames simultaneously,
without relying on error-prone motion histories.
Extensive experiments on four MOVi datasets and
two articulated-body datasets demonstrate substantial improvements in terms of both accuracy and efficiency.
Notably,
\ours is the first neural rigid-body simulator that works effectively on articulated bodies,
being $\sim100\times$ more accurate and $\sim300\times$ faster.
Finally, unlike previous methods,
\ours continues to improve as the training dataset grows,
making it a promising step toward foundation models for rigid-body neural simulation.

\end{abstract}    
\section{Introduction}
\label{sec:intro}

We consider the problem of \emph{feed-forward physical simulation} of rigid bodies using neural networks as an alternative to conventional physics simulators.
This involves training a model that takes the shape, material properties, initial pose, and initial velocity of every body in a scene and predicts how all these bodies will move and interact over time.
The task is challenging because the predicted motion must remain physically plausible over long horizons.
Collisions are particularly difficult because their outcomes depend sensitively on the complex physics of contact.
An \emph{accurate} and \emph{fast} solution would have a major impact on a wide range of applications, from computer graphics~\cite{baraff1997physically,hu2020difftaichi} to embodied AI~\cite{szot2021habitat,liigibson}.

Traditionally, rigid-body dynamics are simulated with physics engines like MuJoCo~\cite{todorov2012mujoco},
PyBullet~\cite{coumans2021pybullet},
Isaac Gym~\cite{makoviychuk2021isaac},
and Genesis~\cite{Genesis,genesis2026genesisworld},
which produce \emph{accurate} trajectories but are computationally \emph{slow}.
As machine learning has transformed many areas of science and engineering \cite{krizhevsky12imagenet,simonyan15very,ronneberger2015unet,he16deep,vaswani2017attention,radford2018improving,silver2018general,jumper2021highly},
we ask \emph{if we can instead use a neural network to simulate physical motion both accurately and quickly}.
The early MeshGraphNets~\cite{pfaff2021meshgraphnets} framework predicts motion by \emph{autoregressively} updating the positions of objects' \emph{surface points},
but this causes rigid objects to deform.
To correct this,
subsequent methods~\cite{allen2023fignet,rubanova2024sdfsim,wei2025hopnet,dou2026rigidformer} use shape matching~\cite{muller2005shape} to fit rigid poses to the predicted point cloud.
However, all these methods still predict the motion of \emph{points} rather than whole objects and recover object poses only indirectly. 
Furthermore,
shape matching is primarily performed during inference rather than also during training.
They also predict \emph{autoregressively} by processing dense point sets at every step. 
This is computationally expensive and allows large errors to arise from collisions and grow rapidly.


In this paper, we take a step towards \emph{accurate} simulation of rigid bodies \emph{in real time}. We introduce \ours, a feed-forward neural network that directly predicts each object's \emph{$\mathrm{SE}(3)$ trajectory}, specifying its position and orientation at any queried time. 
Since each object moves as a whole according to its predicted pose, its shape is preserved exactly, just as a \emph{``physical cast''} preserves the shape it moulds.
Moreover, we predict the states of all objects at all queried times in a single forward pass, taking only milliseconds. 

Our \emph{object-level} $\mathrm{SE}(3)$ design has two benefits. First, it substantially improves accuracy. \ours is trained with translation and rotation losses applied directly to the predicted poses,
rather than enforcing rigidity only during inference. 
The network is therefore optimized for exactly the quantities used in evaluation, reducing position and orientation errors by 53\% and 59\%, respectively (\cref{tab:ablation_movia}).
Second, efficiency is improved. \ours encodes each object's geometry only once and applies attention over a compact set of object-level tokens rather than dense surface points.
It then outputs only a translation and a rotation per object.

Beyond the $\mathrm{SE}(3)$ representation, we show that physical events need not be simulated autoregressively. Prior neural simulators predict each frame using a short history of previous frames.
In contrast, \ours predicts poses at all query times at once, conditioning only on the initial frame.
Our design is inspired by a \emph{key observation} in classical physics:
the complete state of a system at any time determines its state at all earlier and later times~\cite{laplace2012philosophical}.
Thus, \ours's bidirectional time attention allows representations at each query time to communicate with those at earlier and later times.
This lets the model jointly reason about motion before, during, and after any given frame, and this reasoning is particularly important when velocities change abruptly. 
For example, in a two-body collision,
a velocity estimate based on the last two frames can differ from the instantaneous velocity by 86\%.
This reduces the accuracy of baselines that rely on such estimates,
but does not affect \ours (\cref{fig:ablation}).
Moreover, \ours's predictions are never fed back as inputs, so collision errors do not compound over time. 
Predicting all query times jointly yields $10\times$ lower error
and $93\times$ faster inference than an autoregressive variant of our model (\cref{tab:ablation_movia}). Compared with the state-of-the-art, our speedup exceeds $300\times$ (\cref{tab:all_movi,tab:real_world}).

Overall,
\ours achieves a new level of accuracy and efficiency on four MOVi datasets~\cite{greff2021kubric} and two articulated-body datasets.
It outperforms the strongest graph-based and Transformer-based baselines
(HopNet~\cite{wei2025hopnet} and RigidFormer~\cite{dou2026rigidformer}),
while requiring only the initial state rather than multiple ground-truth states.
On MOVi,
\ours achieves $8.2\times$ lower position error and $9.3\times$ lower orientation error than RigidFormer,
while being ${\sim}15\times$ smaller and over $300\times$ faster (\cref{tab:all_movi}).
It simulates 2\,s of motion in about 6\,ms on a single GPU,
enabling real-time applications.
On articulated bodies,
the accuracy gap is even larger.
On Humanoid Robot,
\ours attains a mean position error of 1.91 \vs 443\,mm and a mean orientation error of 0.28$^\circ$ \vs 29.4$^\circ$ (\cref{tab:real_world}).
Finally,
unlike RigidFormer,
\ours continues to improve as the training data grows from 1K to 1M simulations (\cref{fig:data_scaling}),
making it a promising step towards foundation models for neural simulation. 
\section{Related Work}
\label{sec:rel}
\begin{figure*}[tb!]
    \centering
    \includegraphics[width=\textwidth]{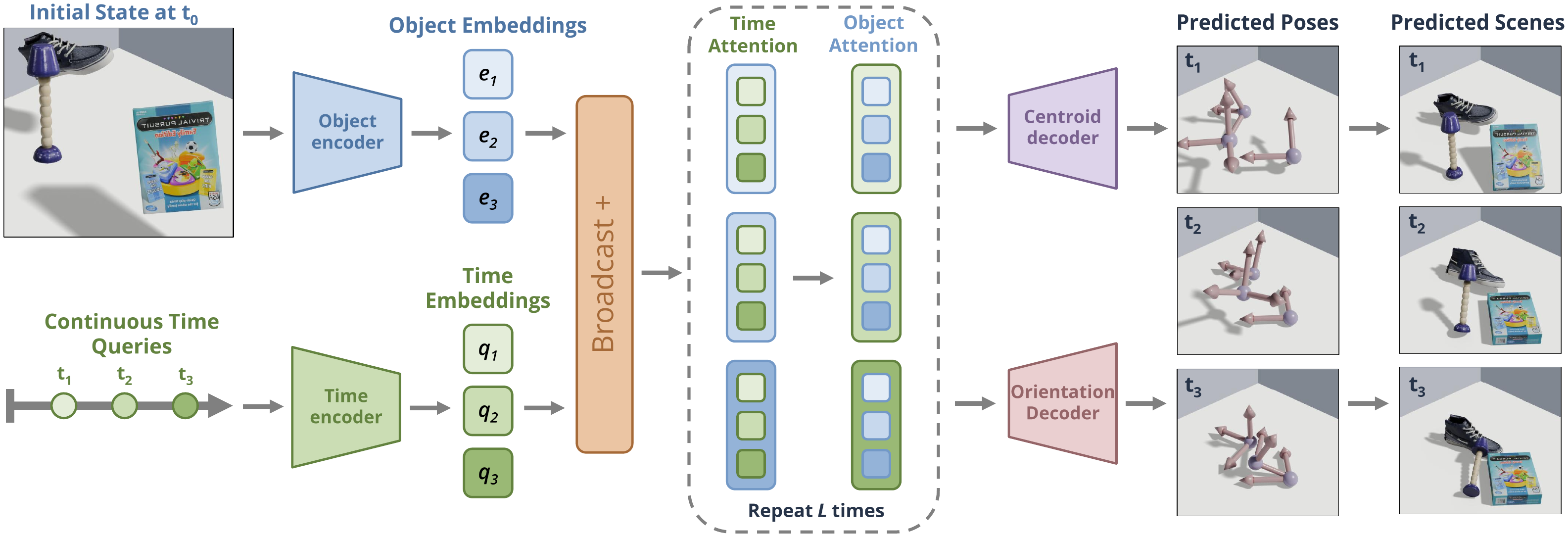}
    \caption{\textbf{Architecture overview.}
    \ours encodes each object's shape, material, and initial pose and velocity at $t_0$ into an object embedding $\mathbf{e}_i$,
    and each continuous time query $t_k$ into a time embedding $\mathbf{q}_k$.
    Broadcast addition combines these embeddings into a grid of object-time tokens,
    which passes through $L$ blocks of alternating time and object attention.
    Time attention lets the tokens for the same object (\textcolor{objblue}{blue boxes}) attend to one another across query times (\textcolor{timegreen}{green shades}),
    while object attention lets tokens at the same query time (\textcolor{timegreen}{green box}) attend to one another across objects (\textcolor{objblue}{blue shades}).
    A centroid decoder and an orientation decoder then predict each object's pose at all query times at once. 
    Finally, applying these predicted poses to each object’s canonical point cloud reconstructs the scene at each time query.
    }
    \label{fig:pipeline}
\end{figure*}

\paragraph{Classical Physics Simulators}
Physics engines such as MuJoCo~\cite{todorov2012mujoco},
PyBullet~\cite{coumans2021pybullet},
Isaac Gym~\cite{makoviychuk2021isaac},
and Genesis~\cite{Genesis}
simulate rigid-body motion using physical equations and numerical contact solvers.
Differentiable simulators such as DiffTaichi~\cite{hu2020difftaichi},
Warp~\cite{macklin2022warp},
and Brax~\cite{freeman2021brax}
support learning and parameter estimation.
However,
these methods still rely on time-intensive physics computations to generate motion.

\paragraph{Neural Physics Simulators}
Early methods, like Interaction Networks~\cite{battaglia2016interaction} and the Neural Physics Engine~\cite{chang2016compositional}, learned dynamics from pairwise object interactions.
For rigid bodies,
existing neural simulators build on mesh-based graph networks~\cite{pfaff2021meshgraphnets,allen2023fignet,rubanova2024sdfsim,wei2025hopnet},
passing messages between mesh vertices~\cite{pfaff2021meshgraphnets} or faces~\cite{allen2023fignet},
sometimes aided by learned signed distance functions~\cite{rubanova2024sdfsim} or higher-order topology~\cite{wei2025hopnet}.
However,
their reliance on mesh connectivity makes their computational cost grow with the number of vertices.
Transformers~\cite{vaswani2017attention,dosovitskiy2021an} have since been used to model long-range collision dependencies~\cite{yu2023learning}. The recent state-of-the-art RigidFormer~\cite{dou2026rigidformer} does not require mesh connectivity,
encoding point clouds~\cite{qi2017pointnet,qi2017pointnetplusplus} into object-level tokens and fitting a rigid transform to a few predicted anchor points per object.
Rigid-motion priors have also proven useful in robotics,
\eg, for predicting the $\mathrm{SE}(3)$ transforms of object parts~\cite{byravan2017se3} or tracking object poses with anchor-based keypoints~\cite{wang20206pack}.



\paragraph{Comparison with \ours}
Despite their differences, earlier neural simulators predict the motion of \emph{surface points} using a short history of states \emph{autoregressively}.
In contrast,
\ours \emph{directly predicts each object's position and orientation}
at all query times \emph{in a single forward pass}.

\section{Method}
\label{sec:method}

We introduce \ours (see \cref{fig:pipeline}),
a feed-forward neural network that takes as input the initial state of a scene and predicts the 3D motion of every rigid object within it,
both \emph{accurately} and \emph{in real time}.
We start by defining the problem in \cref{sec:problem}.
We then describe our architecture (\cref{sec:architecture}):
the object--time tokenization (\cref{sec:encoder}),
the factorized Transformer (\cref{sec:transformer}),
and the direct $\mathrm{SE}(3)$ pose decoding (\cref{sec:decoding}).
Finally,
\cref{sec:objective} details the training objective.

\subsection{Problem Formulation}
\label{sec:problem}
We begin with a scene of $N$ rigid objects,
where each object $i$ is represented by a surface point cloud
$\mathcal{P}_i=\{\bm{p}_{i,n}\}_{n=1}^{P}$,
sampled from the surface of its simulation mesh $\mathcal{M}_i$,
with $\bm{p}_{i,n}\in\mathbb{R}^{3}$ expressed in the object's local frame.
At the initial time $t_0=0$,
the state of object $i$ is given by its
position $\bm{c}_i^0\in\mathbb{R}^{3}$,
velocity $\bm{v}_i^0\in\mathbb{R}^{3}$,
and orientation $\mathbf{R}_i^0\in\mathrm{SO}(3)$.
Each object also has two time-invariant physical properties:
a friction coefficient $\mu_i\in\mathbb{R}$
and a material restitution $m_i\in\mathbb{R}$.
Given this initial scene and a set of query times $\mathcal{T}=\{t_k\}_{k=0}^{T-1}$,
our goal is to predict the pose of every object at every query time.
\ours is a feed-forward neural network $f_{\bm{\theta}}$
that performs this mapping:
\begin{equation}
\label{eq:goal}
    f_{\bm{\theta}}\Big(
        \big\{(\bm{c}_i^0,\bm{v}_i^0,\mathbf{R}_i^0,\mu_i,m_i,\mathcal{P}_i)\big\}_{i=1}^{N},\,
        \mathcal{T}
    \Big)
    \mapsto
    \big\{\mathbf{T}_i^{0\to k}\big\},
\end{equation}
where $\mathbf{T}_i^{0\to k}$ specifies object poses
through relative rotation $\mathbf{R}_i^{0\to k}$ and translation $\mathbf{t}_i^{0\to k}$.
This design substantially differs from existing methods~\cite{pfaff2021meshgraphnets,allen2023fignet,rubanova2024sdfsim,wei2025hopnet,dou2026rigidformer},
which still predict the motion of dense surface points.
Instead, we predict a single \emph{object-level} $\mathrm{SE}(3)$ transformation per object and query time.
The state of object $i$ at time $t_k$ is then given by
\begin{equation}
\label{eq:state_update}
    \bm{c}_i^k=\bm{c}_i^0+\mathbf{t}_i^{0\to k},
    \qquad
    \mathbf{R}_i^k=\mathbf{R}_i^{0\to k}\mathbf{R}_i^0.
\end{equation}
Starting from the initial world-space point cloud,
the same displacement $\mathbf{t}_i^{0\to k}$ and rotation
$\mathbf{R}_i^{0\to k}$ about the initial object centroid
are applied to every surface point.
Moreover,
$f_{\bm{\theta}}$ predicts the $\mathrm{SE}(3)$ transformations at all query times jointly in a single forward pass, rather than one frame at a time.

For clarity,
we have described the formulation for scenes of separate rigid objects.
The same method can apply directly to articulated rigid bodies:
we simply treat each rigid body as a separate object,
and \ours predicts the $\mathrm{SE}(3)$ trajectory of each of these bodies without any change to the architecture (\cref{tab:real_world}). 
However, conditioning inputs may vary across different datasets and are specified where needed.

\subsection{\textbf{\ours} Architecture}
\label{sec:architecture}
\ours is a Transformer~\cite{vaswani2017attention} that operates on a compact grid of \emph{object--time tokens}.
Each token poses a single question as in~\cite{zhang2026d4rt,xia2026gen4p},
\emph{``what is the pose of object $i$ at time $t_k$?''},
and the network answers all $N\times T$ questions jointly.

\subsubsection{Feature Extraction and Tokenization}
\label{sec:encoder}
\paragraph{Geometry Embedding}
To encode the shape of object $i$,
a PointNet++ encoder~\cite{qi2017pointnetplusplus} maps the surface point cloud $\mathcal{P}_i$ to a geometry embedding
$\bm{g}_i=\operatorname{PointNet{+}{+}}(\mathcal{P}_i)\in\mathbb{R}^{d_g}$.
Since the points are expressed in the local frame,
$\bm{g}_i$ captures the \emph{global shape} of the object by itself,
regardless of where the object is placed and how it moves.
The embedding is computed \emph{once} per object and is shared by all query times.

\paragraph{Object Initial-State Embedding}
We then combine the geometry embedding $\bm{g}_i$ of each object with its initial state and physical properties into a single vector,
$\bm{s}_i=\big[\bm{c}_i^0;\,\bm{v}_i^0;\,\bm{\rho}(\mathbf{R}_i^0);\,\mu_i;\,m_i;\,\bm{g}_i\big]\in\mathbb{R}^{14+d_g}$,
where $[\,\cdot\,;\,\cdot\,]$ denotes channel concatenation and
$\bm{\rho}(\mathbf{R})=[\mathbf{R}_{:,1};\,\mathbf{R}_{:,2}]\in\mathbb{R}^{6}$ stacks the first two columns of a rotation matrix,
a continuous representation of $\mathrm{SO}(3)$~\cite{zhou2019continuity}.
A shared two-layer MLP with GELU activation maps this vector to the latent width $D$,
yielding the object embedding $\bm{e}_i=\operatorname{MLP}_{\mathrm{obj}}(\bm{s}_i)\in\mathbb{R}^{D}$.

\paragraph{Time Embedding}
We treat time as a \emph{continuous} query,
so \ours can predict the trajectory at an arbitrary set of query times within the prediction horizon.
Specifically,
given a horizon of $H$ seconds,
each query time is first normalized as $\tau_k=t_k/H\in[0,1]$
and then encoded using Fourier features with $F$ bands~\cite{vaswani2017attention,tancik2020fourier}:
$\bm{\gamma}(\tau_k)\in\mathbb{R}^{1+2F}$ concatenates $\tau_k$ with $\sin(2\pi\,2^{j}\tau_k)$ and $\cos(2\pi\,2^{j}\tau_k)$
for $j=0,\ldots,F{-}1$.
Finally,
a separate two-layer MLP maps these features to the time embedding
$\bm{q}_k=\operatorname{MLP}_{\mathrm{time}}\big(\bm{\gamma}(\tau_k)\big)\in\mathbb{R}^{D}$.

\paragraph{Object--Time Tokens}
Given the $N$ object embeddings $\{\bm{e}_i\}_{i=1}^{N}$
and the $T$ time embeddings $\{\bm{q}_k\}_{k=0}^{T-1}$,
we form one token for every object--time pair by broadcast addition,
$\bm{z}_{i,k}^{(0)}=\bm{e}_i+\bm{q}_k$,
yielding a token grid $\mathbf{Z}^{(0)}\in\mathbb{R}^{N\times T\times D}$.
Each token is thus a \emph{query} for the state of object $i$ at time $t_k$.

\subsubsection{Factorized Object--Time Transformer}
\label{sec:transformer}

The token grid $\mathbf{Z}^{(0)}$ is then processed by a Transformer.
A na\"ive design would apply global self-attention to all $NT$ tokens jointly.
However,
the cost would be quadratic in terms of token count,
\ie, $\mathcal{O}(N^2T^2)$,
and the grid's separate object and time axes would not be explicitly used.
We therefore adapt the \emph{Alternating-Attention}~\cite{wang2025vggt,wang2026vggt}
to alternate between attention along the time and object axes.
Below,
$\operatorname{attn}$ denotes a standard pre-normalization Transformer block.

\paragraph{Time Attention}
Time attention is applied independently to the tokens $\mathbf{Z}_{i,:}\in\mathbb{R}^{T\times D}$ of each object $i$,
which we denote
$\mathbf{Z}'=\operatorname{attn}_{\mathrm{time}}(\mathbf{Z})=\big(\operatorname{attn}(\mathbf{Z}_{1,:}),\ldots,\operatorname{attn}(\mathbf{Z}_{N,:})\big)$.
Note that
our time attention is \emph{bidirectional},
\ie, it uses no causal mask~\cite{chen2024diffusion,huang2026self}.
Each object's token at $t_k$ attends to its latent tokens
at earlier and later query times.
These tokens are computed from the initial scene and query times,
not from extra ground-truth states.
So the model can reason about the motion before, during, and after an event such as a collision.

\paragraph{Object Attention}
Object attention is similar,
but applied independently to the tokens $\mathbf{Z}_{:,k}\in\mathbb{R}^{N\times D}$ of all objects at each query time $t_k$,
which we denote
$\mathbf{Z}'=\operatorname{attn}_{\mathrm{obj}}(\mathbf{Z})=\big(\operatorname{attn}(\mathbf{Z}_{:,0}),\ldots,\operatorname{attn}(\mathbf{Z}_{:,T-1})\big)$.
This is how object contact or collisions are handled.
Since we use no object-index embeddings,
object attention is permutation equivariant,
and the same network handles scenes with any number of objects.
Each of the $L$ layers applies time attention followed by object attention,
$\mathbf{Z}^{(\ell)}=\operatorname{attn}_{\mathrm{obj}}\big(\operatorname{attn}_{\mathrm{time}}(\mathbf{Z}^{(\ell-1)})\big)$,
which reduces the per-layer cost to $\mathcal{O}\big(NT(N+T)\big)$.

\begin{figure*}[tb]
    \centering
    \includegraphics[width=\textwidth]{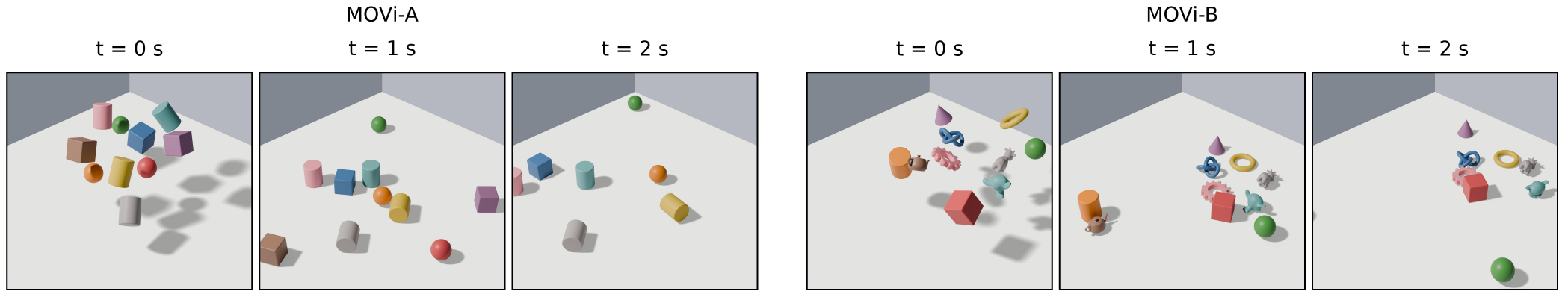}
    \vspace{-2em}
    \caption{\textbf{Predicted simulations by \ours on the Movi-A and Movi-B test set.}
    Each example shows snapshots at $t=0$, $1$, and $2$\,s.}
    \label{fig:movi_ab_examples}
\end{figure*}
\begin{figure*}[tb!]
    \centering
    \includegraphics[width=\textwidth]{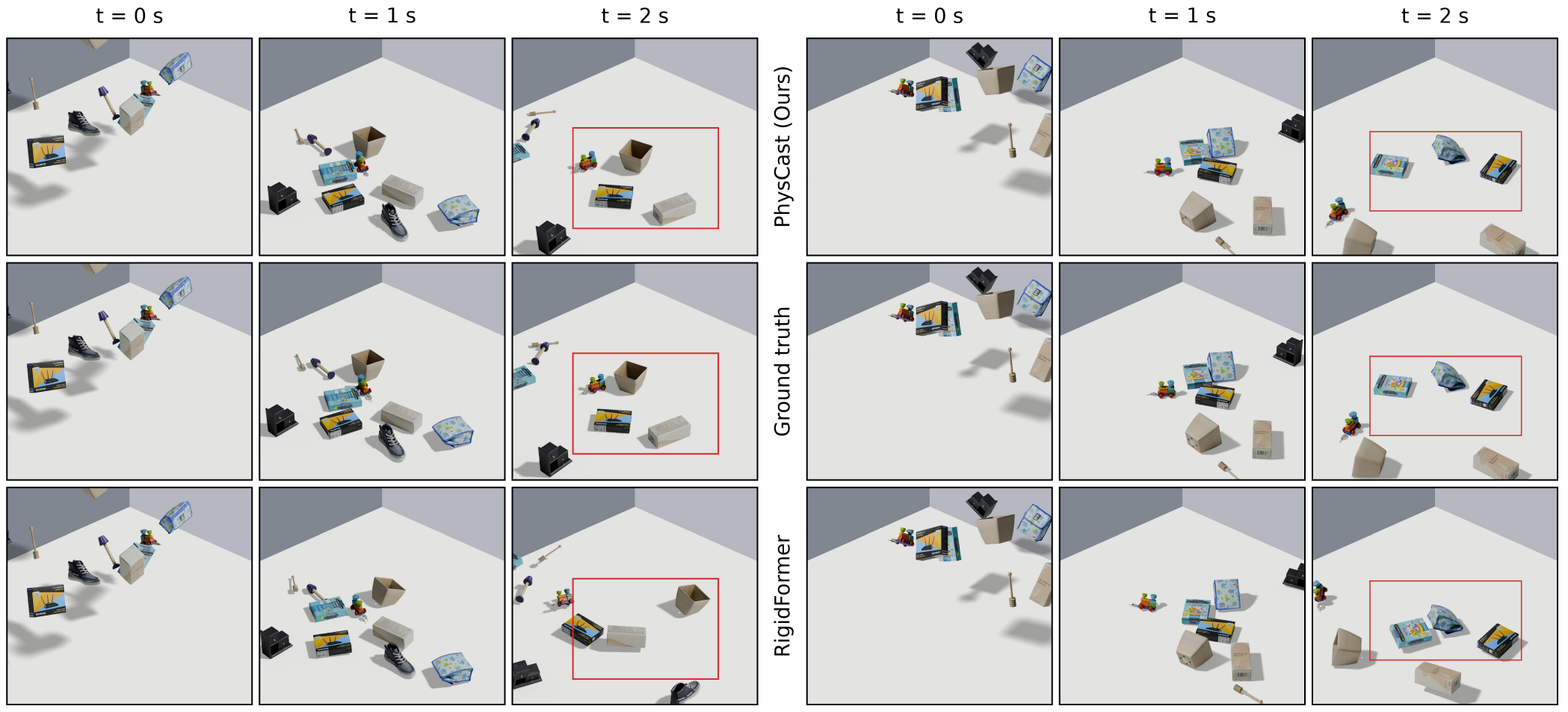}
    \vspace{-2em}
    \caption{\textbf{Qualitative comparison of \ours, ground truth, and RigidFormer~\cite{dou2026rigidformer} on MOVi-C test samples.}
    RigidFormer's predictions deviate from the ground truth,
    especially at $t=2$\,s,
    while \ours remains accurate.
    For example,
    at $t=2$\,s in the left example,
    \ours accurately predicts the poses of the four objects inside the red box,
    while RigidFormer's predictions have high errors.
    }
    \label{fig:movi_visual}
\end{figure*}

\subsubsection{Direct \texorpdfstring{$\mathrm{SE}(3)$}{SE(3)} Decoding}
\label{sec:decoding}

The output tokens $\mathbf{Z}^{(L)}$ of the last Transformer block are decoded by two linear heads.
One head predicts each object's translation from its initial position,
while the other predicts its rotation relative to its initial orientation.
Together,
these predictions determine the object's pose at each query time.

\paragraph{Translation}
The translation head first predicts a normalized 3D displacement $\mathbf{u}_i^k$.
The prediction in world units is
$\mathbf{t}_i^{0\to k}=\bm{\sigma}\odot\mathbf{u}_i^k$,
where $\odot$ denotes element-wise multiplication
and $\bm{\sigma}\in\mathbb{R}^{3}$ contains per-axis displacement scales.
These scales are computed as the per-axis root-mean-square displacements
of objects from their initial positions over the training set.
The predicted displacement is added to the initial position
to obtain the predicted position
$\hat{\bm{c}}_i^k=\bm{c}_i^0+\mathbf{t}_i^{0\to k}$.

\paragraph{Rotation}
The rotation head predicts the relative rotation $\hat{\mathbf{R}}_i^{0\to k}$
in the same continuous 6D representation $\bm{\rho}(\cdot)$ used for the input orientation.
Specifically, the head outputs an offset $\Delta\bm{\rho}_i^{k}\in\mathbb{R}^{6}$ from the identity,
$\hat{\bm{\rho}}_i^{0\to k}=\bm{\rho}(\mathbf{I})+\Delta\bm{\rho}_i^{k}$,
where $\bm{\rho}(\mathbf{I})=[1,0,0,0,1,0]^{\top}$.
We then split $\hat{\bm{\rho}}_i^{0\to k}=[\bm{a}_1;\bm{a}_2]$ into two 3D vectors
and map them to $\mathrm{SO}(3)$ by Gram--Schmidt orthonormalization~\cite{zhou2019continuity}:
$\bm{b}_1=\mathcal{N}(\bm{a}_1)$,
$\bm{b}_2=\mathcal{N}\big(\bm{a}_2-(\bm{b}_1^{\top}\bm{a}_2)\,\bm{b}_1\big)$,
and $\hat{\mathbf{R}}_i^{0\to k}=\big[\bm{b}_1,\,\bm{b}_2,\,\bm{b}_1\times\bm{b}_2\big]$,
where $\mathcal{N}(\bm{x})=\bm{x}/\max(\|\bm{x}\|_2,\epsilon)$.
We use a small positive $\epsilon$ to prevent division by zero
or small vector norms.
The result is a valid rotation matrix,
which is applied to the initial orientation
to obtain the predicted orientation:
$\hat{\mathbf{R}}_i^{k}=\hat{\mathbf{R}}_i^{0\to k}\mathbf{R}_i^{0}$.

\subsection{Training Objective}
\label{sec:objective}
We train \ours end-to-end by supervising the predicted poses directly,
using the loss
$\mathcal{L}=\lambda_{\mathrm{trans}}\mathcal{L}_{\mathrm{trans}}+\lambda_{\mathrm{rot}}\mathcal{L}_{\mathrm{rot}}$,
where $\lambda_{\mathrm{trans}}$ and $\lambda_{\mathrm{rot}}$ balance the two terms.
Both terms are averaged over all $N$ objects and the query times $k=1,\ldots,T{-}1$;
the initial frame $t_0$ is excluded
because initial poses are given as input.
The translation loss is the mean squared error between the predicted and ground-truth positions,
normalized per axis by the displacement scales $\bm{\sigma}$ so that all three axes contribute on a comparable scale:
\begin{equation}
\label{eq:loss_trans}
    \mathcal{L}_{\mathrm{trans}}
    =
    \frac{1}{3N(T-1)}
    \sum_{k=1}^{T-1}\sum_{i=1}^{N}
    \big\|
        (\hat{\bm{c}}_i^{k}-\bm{c}_i^{k})
        \oslash\bm{\sigma}
    \big\|_2^2,
\end{equation}
where $\oslash$ denotes element-wise division.
The rotation loss penalizes the squared geodesic distance on $\mathrm{SO}(3)$,
\ie, the squared angle of the residual rotation between the predicted orientation $\hat{\mathbf{R}}_i^{k}$ and the ground truth orientation $\mathbf{R}_i^{k}$,
\begin{equation}
\label{eq:loss_rot}
    \mathcal{L}_{\mathrm{rot}}
    =
    \frac{1}{N(T-1)}
    \sum_{k=1}^{T-1}\sum_{i=1}^{N}
    \big(\phi_i^{k}\big)^{2},
\end{equation}
where
$\phi_i^{k}=\arccos\big(\tfrac{1}{2}\big(\operatorname{tr}\big((\hat{\mathbf{R}}_i^{k})^{\top}\mathbf{R}_i^{k}\big)-1\big)\big)\in[0,\pi]$
is the rotation angle of $(\hat{\mathbf{R}}_i^{k})^{\top}\mathbf{R}_i^{k}$.
These losses penalize the position and orientation errors measured during evaluation in previous works~\cite{dou2026rigidformer,allen2023fignet,rubanova2024sdfsim,wei2025hopnet} and our own work (\cref{sec:exp}).
\section{Experiments}
\label{sec:exp}

\subsection{Experimental Setup}
\label{sec:settings}

\paragraph{Metrics}
Following~\cite{dou2026rigidformer,allen2023fignet,rubanova2024sdfsim,wei2025hopnet},
we report Translation RMSE (mm) for per-object centroid position and Orientation RMSE (deg) via quaternion geodesic distance on the test sets.
Three training runs with different random seeds are conducted, and errors averaged.
To assess efficiency,
we also report the wall-clock inference time for simulating a full test trajectory on a single H200 GPU, averaged over the test set. 
 
\begin{table*}[tb!]
\centering
\caption{
\textbf{Quantitative comparison on MOVi.}
Each cell reports centroid position RMSE (mm) / orientation RMSE ($^\circ$) at prediction horizons of 50, 75, and 100 frames,
as well as the mean over all frames.
Time is the mean inference time (ms) per full trajectory. 
PhysiFormer does not enforce rigidity and its predictions do not define unique rigid-body poses, so we do not report orientation errors for this model.
\ours outperforms the previous state-of-the-art, RigidFormer~\cite{dou2026rigidformer}, by a large margin.
Moreover,
\ours simulates a 100-frame (2\,s) trajectory in about 6\,ms on a single NVIDIA H200 GPU.
This enables real-time neural simulation,
and is significant for many downstream applications.
}
\label{tab:all_movi}

\resizebox{\textwidth}{!}{%
\begin{tabular}{@{}l ccccc ccccc@{}}
\toprule
\multirow{2}{*}{\textbf{Model}} & \multicolumn{5}{c}{\textbf{MOVi-S}}
& \multicolumn{5}{c}{\textbf{MOVi-A}} \\
\cmidrule(lr){2-6}
\cmidrule(lr){7-11}
 & 50 & 75 & 100 & Mean & Time (ms)
      & 50 & 75 & 100 & Mean & Time (ms)\\
\midrule
PhysiFormer~\cite{chen2026physiformer}
& 57.4 / --
& 150 / --
& 241 / --
& 96.4 / --
& 52041
& 66.3 / --
& 177 / --
& 287 / --
& 116 / --
& 51903 \\
HopNet~\cite{wei2025hopnet}
& 25.4 / 11.5
& 61.8 / 21.0
& 105 / 25.4
& 44.9 / 13.2
& 51693.1
& 85.1 / 17.1
& 173 / 27.1
& 271 / 35.5
& 120 / 18.9
& 37704.6 \\
RigidFormer~\cite{dou2026rigidformer}
& 20.8 / 8.58
& 49.4 / 16.0
& 85.6 / 18.7
& 36.4 / 9.85
& 1826.20
& 81.3 / 14.6
& 163 / 23.6
& 257 / 30.1
& 114 / 16.2
& 1761.79 \\
\midrule
\ours (ours)
& \textbf{2.36 / 0.485}
& \textbf{4.35 / 0.612}
& \textbf{9.01 / 1.08}
& \textbf{3.54 / 0.535}
& \textbf{5.88}
& \textbf{8.02 / 1.00}
& \textbf{14.0 / 2.00}
& \textbf{27.8 / 3.73}
& \textbf{10.6 / 1.44}
& \textbf{5.76} \\
\bottomrule
\end{tabular}%
}

\vspace{0.5cm}

\resizebox{\textwidth}{!}{%
\begin{tabular}{@{}l ccccc ccccc@{}}
\toprule
\multirow{2}{*}{\textbf{Model}} & \multicolumn{5}{c}{\textbf{MOVi-B}}
& \multicolumn{5}{c}{\textbf{MOVi-C}} \\
\cmidrule(lr){2-6}
\cmidrule(lr){7-11}
 & 50 & 75 & 100 & Mean & Time (ms)
      & 50 & 75 & 100 & Mean & Time (ms)\\
\midrule
PhysiFormer~\cite{chen2026physiformer}
& 79.8 / --
& 208 / --
& 338 / --
& 138 / --
& 52236
& 174 / --
& 334 / --
& 485 / --
& 223 / --
& 51957 \\
HopNet~\cite{wei2025hopnet}
& 94.2 / 15.1
& 180 / 20.8
& 284 / 26.7
& 126 / 15.5
& 259830.9
& 121 / 23.1
& 230 / 26.7
& 361 / 30.8
& 158 / 21.1
& 335489.4 \\
RigidFormer~\cite{dou2026rigidformer}
& 80.5 / 14.5
& 158 / 20.4
& 245 / 25.2
& 109 / 14.9
& 1863.54
& 109 / 19.4
& 211 / 23.0
& 322 / 26.1
& 143 / 17.9
& 1837.15 \\
\midrule
\ours (ours)
& \textbf{9.53 / 1.91}
& \textbf{21.6 / 4.49}
& \textbf{37.2 / 7.16}
& \textbf{14.9 / 2.95}
& \textbf{6.07}
& \textbf{24.8 / 7.53}
& \textbf{49.4 / 9.55}
& \textbf{77.4 / 11.2}
& \textbf{33.5 / 7.17}
& \textbf{5.99} \\
\bottomrule
\end{tabular}%
}



\end{table*}

\begin{table*}[tb!]
\centering
\caption{
\textbf{Ablation study.}
Errors are position RMSE (mm) / orientation RMSE ($^\circ$).
Time is the mean inference time (ms) per full trajectory.
}
\label{tab:ablation_movia}

\resizebox{0.775\textwidth}{!}{%
\begin{tabular}{@{}lllccccc@{}}
\toprule
\textbf{Case} & \textbf{Prediction Strategy} & \textbf{Predicted Output}
& \textbf{50} & \textbf{75} & \textbf{100} & \textbf{Mean} & \textbf{Time (ms)} \\
\midrule
\texttt{A} & Parallel & Pose
& \textbf{8.02 / 1.00}
& \textbf{14.0 / 2.00}
& \textbf{27.8 / 3.73}
& \textbf{10.6 / 1.44}
& \textbf{5.76} \\

\texttt{B} & Parallel & Surface Points
& 17.1 / 2.55
& 29.3 / 4.63
& 58.0 / 8.49
& 22.4 / 3.47
& 6.32 \\

\texttt{C} & Sequential & Pose
& 91.4 / 7.35
& 141 / 15.2
& 264 / 24.2
& 113 / 10.2
& 538 \\

\texttt{D} & Sequential & Surface Points
& 117 / 9.96
& 180 / 20.6
& 341 / 34.5
& 142 / 13.8
& 587 \\

\bottomrule
\end{tabular}%
}
\end{table*}

\paragraph{Baselines}
We compare \ours with the strongest graph-based baseline, HopNet~\cite{wei2025hopnet},
the strongest Transformer-based baseline, RigidFormer~\cite{dou2026rigidformer}, and the diffusion-based PhysiFormer ~\cite{chen2026physiformer}.
RigidFormer is the latest and strongest baseline, outperforming all previous methods in terms of accuracy and efficiency.
The baselines receive all the inputs that \ours receives
(e.g. positions, velocities, restitution, etc.),
but they receive these inputs for multiple frames, 
which gives them an advantage.
We train all the baselines and \ours on the same datasets.

\paragraph{Implementation}
\ours is trained from scratch following the framework in~\cref{sec:architecture} and the loss in~\cref{sec:objective}.
Our Transformer uses a latent width of $256$,
$6$ layers,
$8$ attention heads,
and a feed-forward hidden width of $1024$.
We train on an H200 GPU using the AdamW optimizer,
with an initial learning rate of $3\times10^{-4}$,
stepwise learning rate decay,
and batch size of $64$. 
We set $\lambda_{\mathrm{trans}}=0.9$ and $\lambda_{\mathrm{rot}}=0.1$. 
Further implementation details are provided in Appendix~\ref{sec:supp_implementation}.

\subsection{Main Results}
\label{sec:main}

\paragraph{Datasets}
Following~\cite{dou2026rigidformer},
we first evaluate on the MOVi (Multi-Object Video) datasets~\cite{greff2021kubric},
including
\emph{MOVi-S} (only spheres),
\emph{MOVi-A} (basic geometric shapes),
and \emph{MOVi-B} (more complex shapes).
While prior work~\cite{dou2026rigidformer} trains and evaluates only on these three,
we also train and evaluate on the more challenging \emph{MOVi-C} dataset,
which contains real-world objects from Google Scanned Objects~\cite{downs2022google}.
Each dataset contains 1M training, 10K validation, and 10K test trajectories.
In each trajectory, 
the initial state of every object
(\ie, its shape, position, velocity, orientation, friction, and material restitution)
is randomized.
Further details on the datasets and their generation are provided in Appendix~\ref{sec:supp_datasets}.

\paragraph{Results}
\Cref{tab:all_movi} compares \ours with state-of-the-art neural simulators on the four MOVi datasets.
\ours outperforms them on every dataset and at every prediction horizon.
While RigidFormer is up to $183\times$ faster than the earlier HopNet,
it reduces the position and orientation errors by only $1.14\times$ and $1.18\times$ on average.
\ours instead reduces the errors of RigidFormer by $8.2\times$ and $9.3\times$ on average,
while also running over $300\times$ faster.
Specifically,
our model's accuracy gains exceed $10\times$ in both metrics on MOVi-S and MOVi-A,
and remain substantial on the most challenging MOVi-C ($4.3\times$ and $2.5\times$).
In terms of speed,
\ours simulates 2\,s trajectories in about 6\,ms on a single NVIDIA H200 GPU, 
which is much faster than real time.
In comparison,
the physics simulator takes about 50--70\,s to generate the same trajectories.
This speedup addresses the core motivation for neural simulation:
reducing the computational time required by traditional physics simulators. \Cref{fig:movi_ab_examples} shows predicted simulations by \ours on Movi-A and Movi-B. Furthermore, \Cref{fig:movi_visual} qualitatively compares predictions of \ours and RigidFormer on the challenging MOVi-C dataset, showing the accuracy gap.

\subsection{Ablation Studies}
\label{sec:ablations}

\begin{figure}[tb!]
    \centering
    \includegraphics[width=\columnwidth]{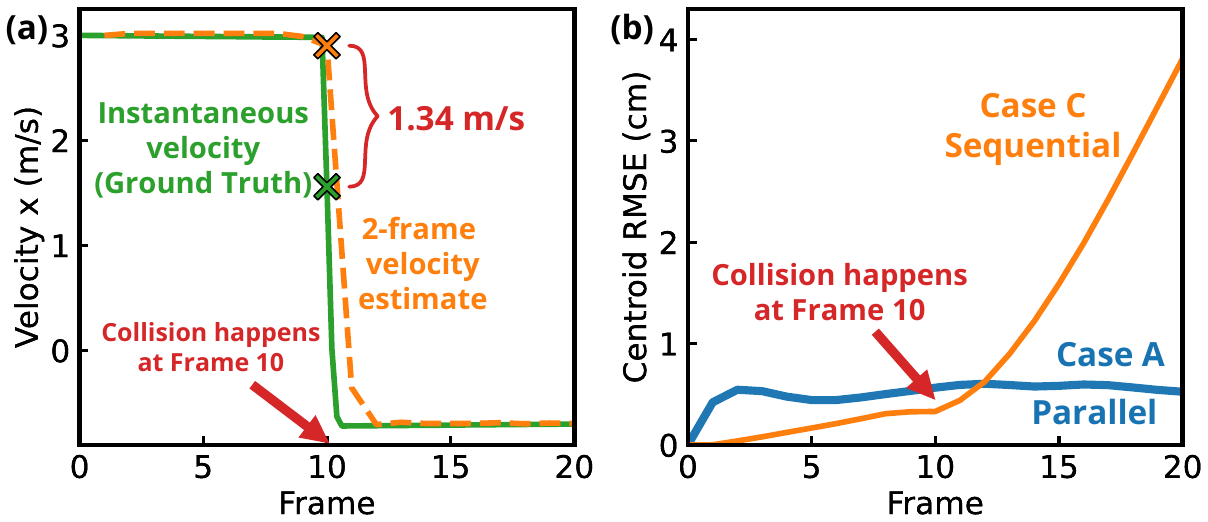}
    \caption{
    \textbf{Collision analysis.}
    (a) Difference between the simulator's instantaneous velocity and Case \texttt{C}'s two-frame velocity estimates.
    (b) Comparison of error growth in Case \texttt{A} and Case \texttt{C}.
    }
    \label{fig:ablation}
\end{figure}

\begin{figure}[tb!]
    \centering
    \includegraphics[width=\columnwidth]{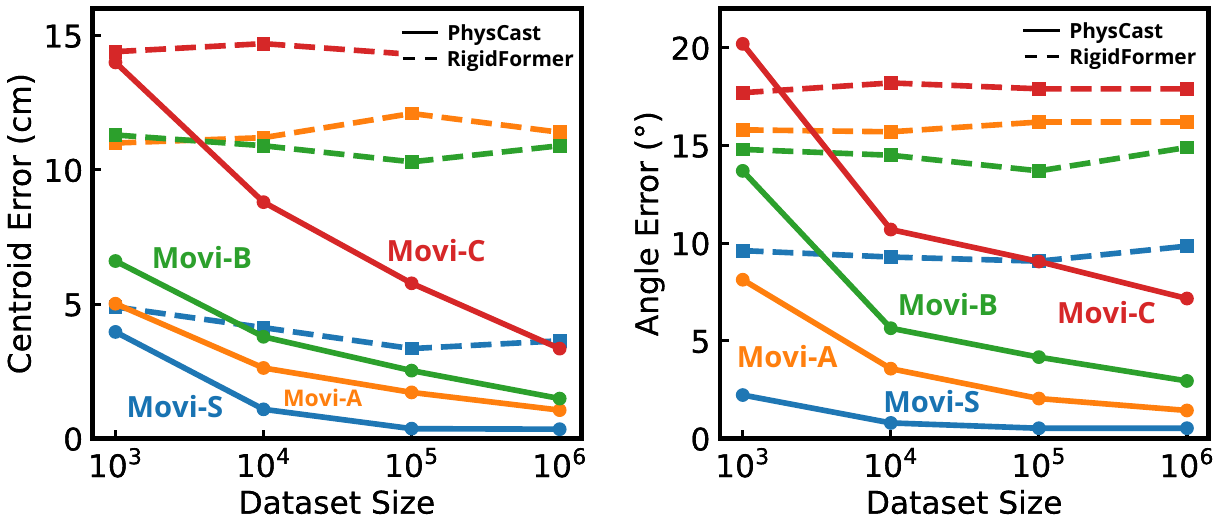}
    \caption{
    \textbf{Data scaling behavior} of \ours and RigidFormer \cite{dou2026rigidformer}.
    As the dataset grows from 1K to 1M,
    \ours's errors decrease steadily,
    whereas those of RigidFormer remain nearly flat.
    }
    \label{fig:data_scaling}
\end{figure}

We conduct thorough ablations on the MOVi-A dataset to analyze the reasons contributing to \ours's performance.
Results are shown in~\cref{tab:ablation_movia,fig:ablation,fig:data_scaling}.
Case \texttt{A} is our full model.
Case \texttt{B} removes direct pose prediction,
Case \texttt{C} removes parallel prediction,
and Case \texttt{D} removes both.

\paragraph{Importance of Direct $\mathrm{SE}(3)$ Prediction}
We first replace direct $\mathrm{SE}(3)$ prediction with the point-based formulation of prior work~\cite{allen2023fignet,rubanova2024sdfsim,wei2025hopnet} to make our Case~\texttt{B} variant.
Case~\texttt{B} is trained to predict the motion of dense surface points,
with shape matching~\cite{muller2005shape} applied only during inference to recover rigid poses.
As shown in \cref{tab:ablation_movia},
direct pose prediction (Case~\texttt{A}) reduces position and orientation errors by 53\% and 59\%, respectively, 
while also being faster than Case~\texttt{B} (5.76 \vs 6.32\,ms).
We partially attribute this accuracy gap to the train--test mismatch:
Case~\texttt{B} is trained on point predictions but evaluated on the poses subsequently fitted to those points.
Since the point-based loss does not enforce rigidity,
non-rigid errors in the predicted points propagate to the recovered poses.
In contrast,
Case~\texttt{A} is trained on exactly the quantities used in evaluation,
and rigidity holds by construction.
We also tested Case~\texttt{B-DSM},
a variant of Case~\texttt{B} with differentiable shape matching during training.
However, this variant reduces Case~\texttt{B}'s position and orientation errors by only 7.2\% and 2.1\%. We partially attribute Case~\texttt{B-DSM}'s limited success to severe deformation of the predicted point cloud before shape matching,
with further details provided in Appendix~\ref{sec:supp_ablations}.
We therefore just use direct pose prediction,
which is both simpler and more effective.

\paragraph{Importance of Parallel Prediction}
Parallel prediction is central to both \ours's \emph{accuracy} and its \emph{efficiency}.
To isolate its effect,
Case~\texttt{C} retains our $\mathrm{SE}(3)$ prediction but predicts poses autoregressively,
by conditioning each step on the two previously predicted frames, as in RigidFormer~\cite{dou2026rigidformer}.
Predicting all query times in parallel (Case~\texttt{A}) reduces position and orientation errors by $10.7\times$ and $7.1\times$ compared with Case~\texttt{C}.
It also reduces the inference time by $93\times$
because Case~\texttt{C} requires 100 sequential steps to simulate 2\,s at 50\,Hz (the default frame rate of~\cite{dou2026rigidformer}).
A higher frame rate could improve the two-frame velocity estimate,
but would require even more sequential steps and runtime.
Finally,
Case~\texttt{D} removes both design choices and follows the formulation of prior works,
predicting surface points autoregressively.
It produces larger errors (142\,mm and 13.8$^\circ$)
than both Case~\texttt{B} and Case~\texttt{C}.
This shows that each design choice improves accuracy on its own and that the two are complementary.

\paragraph{Collision Analysis}
To understand why parallel prediction is more accurate,
we constructed a controlled MOVi-A evaluation set 
in which two objects start on the floor,
move towards each other,
and collide at around frame 10 (further details on this set are in Appendix~\ref{sec:supp_collision}).
\Cref{fig:ablation}a shows that the two-frame velocity estimate in Case~\texttt{C} matches the ground truth instantaneous velocity before the collision 
when the objects move at nearly constant velocity.
However,
the estimate deviates during the collision.
For example,
at frame 10,
the estimate is 2.90\,m/s,
while the true velocity is 1.56\,m/s,
giving an error of 86\%.
This happens because the ground-truth simulator updates velocities every 0.4\,ms,
while Case~\texttt{C} uses consecutive frames spaced 20\,ms apart.
A finite-difference velocity estimate across a collision therefore mixes pre- and post-collision motion.
Consequently,
although Case~\texttt{C} is more accurate than Case~\texttt{A} before the collision (\cref{fig:ablation}b),
it mispredicts frame 11.
Since each prediction is fed back as input for the next step,
the error grows rapidly afterward.
In contrast, Case~\texttt{A}'s error remains nearly constant,
and after the collision, 
is on average $3.63\times$ lower.
This is because it is conditioned only on the initial state,
and its bidirectional time attention lets the tokens before and after the collision exchange information.
Blocking attention between the pre-collision and post-collision frames increases its error at the final frame by $14.9\times$.
Therefore, this exchange is key to producing coherent motion across contact and collisions.

\paragraph{Data Scaling Behavior}
\Cref{fig:data_scaling} shows how \ours and RigidFormer scale as the training set grows from 1K to 1M simulations.
With a small 1K dataset,
the two models perform similarly,
and \ours has higher orientation error on MOVi-C.
However,
while the errors of RigidFormer remain nearly flat on all four datasets,
those of \ours decrease steadily.
For example, on MOVi-C,
our model's position error drops from about 14\,cm to 3.4\,cm,
and its orientation error from about 20$^\circ$ to 7.2$^\circ$.
We attribute this difference in scaling behavior to RigidFormer's reliance on two-frame motion estimates,
which remain inaccurate around collisions regardless of the amount of training data.
In contrast, \ours does not rely on inaccurate two-frame motion estimates.
Its favorable scaling makes it a \emph{promising step towards foundation models for neural rigid-body simulation}.

\begin{figure*}[tb!]
    \centering
    \includegraphics[width=\textwidth]{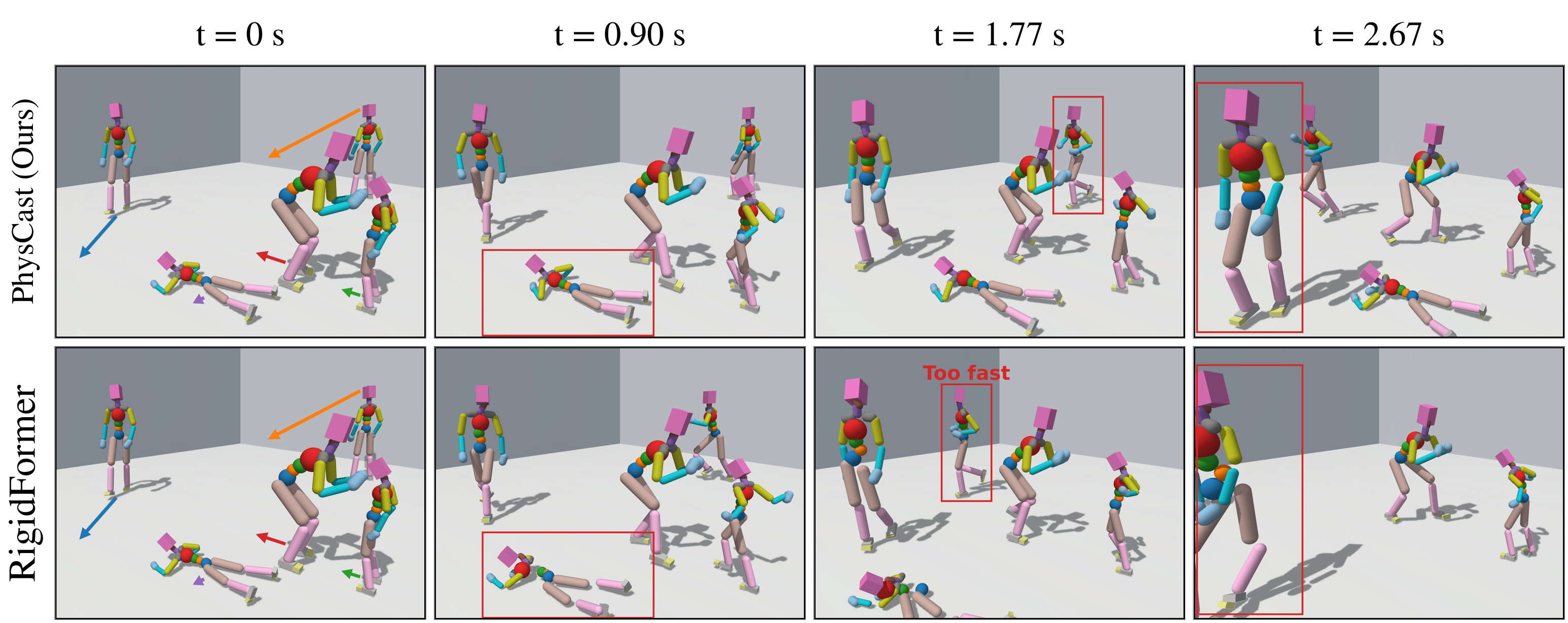}
    \caption{\textbf{Qualitative comparison on Humanoid Robot.}
    Rows show the predictions of \ours and RigidFormer~\cite{dou2026rigidformer}. Columns show four selected time steps. In the initial frame, arrow directions indicate target movement directions and arrow lengths indicate target speeds. Arrow colors indicate motion styles: \textcolor{styleblue}{happy walking}, \textcolor{styleorange}{high-energy jogging}, \textcolor{stylegreen}{child-like walking}, \textcolor{stylered}{crouched movement}, and \textcolor{stylepurple}{crawling}. Different rigid bodies are shown in different colors. The red boxes highlight RigidFormer’s errors and the corresponding predictions from \ours.
    }
    \label{fig:robotic_visuals}
\end{figure*}

\begin{table*}[tb!]
\centering
\caption{
\textbf{Quantitative comparison on Humanoid Robot and Robotic Arm.}
Each cell reports centroid error (mm) / angle error ($^\circ$) at frames 50, 75, and 100,
mean errors across all 100 frames,
and mean inference time (ms).
HopNet is not applicable to articulated bodies.
}
\label{tab:real_world}

\resizebox{\textwidth}{!}{%
\begin{tabular}{@{}lcccccccccc@{}}
\toprule
& \multicolumn{5}{c}{\textbf{Humanoid Robot}}
& \multicolumn{5}{c}{\textbf{Robotic Arm}} \\
\cmidrule(lr){2-6}
\cmidrule(lr){7-11}
Model & 50 & 75 & 100 & Mean & Time (ms)
      & 50 & 75 & 100 & Mean & Time (ms) \\
\midrule
RigidFormer~\cite{dou2026rigidformer}
& 418 / 31.1
& 652 / 30.6
& 793 / 37.8
& 443 / 29.4
& 2,470.87
& 246 / 77.3
& 445 / 92.5
& 650 / 99.9
& 315 / 70.4
& 3,048.11 \\
\ours (ours)
& \textbf{1.70 / 0.245}
& \textbf{1.83 / 0.276}
& \textbf{3.55 / 0.502}
& \textbf{1.91 / 0.284}
& 7.20
& \textbf{0.574 / 0.265}
& \textbf{0.642 / 0.235}
& \textbf{0.741 / 0.371}
& \textbf{0.570 / 0.271}
& 8.04 \\
\bottomrule
\end{tabular}%
}
\end{table*}

\subsection{Experiments on Articulated Bodies}
\label{sec:applications}

Our framework can easily be extended to articulated rigid bodies without any architectural changes.
As described in \cref{sec:problem},
we treat each rigid body as a separate object
and predict the $\mathrm{SE}(3)$ trajectories of these objects in parallel.
The joint constraints are not given as input;
the model learns the relationships between connected bodies from data.

\paragraph{Datasets}
We evaluate on two articulated-body datasets,
\emph{Humanoid Robot} and \emph{Robotic Arm},
each with 100K training, 10K validation, and 10K test trajectories.
Humanoid Robot covers five motion styles:
\emph{jogging, crawling, crouched movement, child-like walking}, and \emph{happy walking}.
Each trajectory randomizes the initial pose of the robot
and the speed and direction of the target motion.
Robotic Arm covers five manipulation tasks:
\emph{opening a cabinet drawer, a microwave, a window, or a fridge},
and \emph{emptying a dishwasher}.
Each trajectory randomizes the initial poses of the arm and the manipulated object.
RigidFormer~\cite{dou2026rigidformer} evaluated only next-step prediction on a simpler humanoid dataset.
In comparison,
we train and evaluate both \ours and RigidFormer on datasets with more diverse motions,
including contact-rich interactions between a robot arm and articulated objects.
Further details of the datasets are provided in Appendix~\ref{sec:supp_datasets}.

\paragraph{Results}
As shown in \cref{tab:real_world},
\ours reduces the mean position and orientation errors of RigidFormer by over $100\times$ on both datasets,
\eg, from 443 to 1.91\,mm and from 29.4$^\circ$ to 0.284$^\circ$ on Humanoid Robot,
while being over $300\times$ faster.
RigidFormer fails because its errors grow rapidly over time.
For example, when given the two previous ground-truth frames at inference,
its mean next-step errors are only 2.49\,mm in position and 0.439$^\circ$ in orientation on Humanoid Robot.
However,
its errors grow substantially during sequential rollout.
\ours avoids this issue by using only the ground-truth initial state to predict all frames in parallel.

\Cref{fig:teaser,fig:robotic_visuals} illustrate the performance difference qualitatively.
RigidFormer's predictions lose the articulated structure and deviate from the target motion,
whereas \ours maintains coherent structures and follows each robot's target motion,
even under challenging conditions.

\section{Conclusion}
\label{sec:conclusion}

We presented \ours,
a feed-forward network that simulates rigid bodies \emph{accurately} and \emph{in real time}.
Its success rests on two design choices:
predicting the $\mathrm{SE}(3)$ trajectory of objects directly,
and predicting poses at all query times in parallel with time attention.
\ours outperforms the state-of-the-art RigidFormer~\cite{dou2026rigidformer} by a large margin on four MOVi datasets and two articulated-body datasets.
It simulates 2\,s of motion in about 6\,ms,
over $300\times$ faster than RigidFormer,
making it useful for real-time applications.

\paragraph{Limitations and future work}
\ours predicts trajectories only within the maximum time horizon seen during training.
Moreover,
it has so far been evaluated only on synthetic data.
Estimating the initial state from images or videos,
extending the horizon (\eg by chaining predictions over successive windows),
and training on more diverse simulations are natural next steps.
Given its favorable scaling behavior,
we believe that \ours is a promising step towards foundation models for neural simulation.



\section{Acknowledgements}
\label{sec:acknowledgements}
This research is supported by the NTU SUG-NAP and National Research Foundation, Singapore,
under its NRF Fellowship Award NRF-NRFF17-2025-0009. We would like to acknowledge the High
Performance Computing Centre of Nanyang Technological University Singapore, for providing the computing resources, facilities, and services that have contributed significantly to this work.

{
    \small
    \bibliographystyle{ieeenat_fullname}
    \bibliography{chuanxia_general,chuanxia_specific,main}
}

\clearpage
\onecolumn
\raggedbottom

\setcounter{page}{1}

\begingroup
\renewcommand{\twocolumn}[1][]{#1}
\maketitlesupplementary
\endgroup

\appendix

\section{Dataset Details}
\label{sec:supp_datasets}

\subsection{MOVi Datasets}
\label{sec:supp_movi}
Object states are recorded at 50 Hz, producing 101 states, including the initial state. MOVi-S contains spheres. MOVi-A contains three basic shapes: spheres, cubes, and cylinders. MOVi-B contains ten shape types: sphere, cube, cylinder, cone, torus, torus knot, gear, teapot, Suzanne, and Spot. MOVi-C uses eleven scanned objects: a shoe, router box, concealer box, video-game case, board-game box, plant pot, lunch bag, bookend, lamp, honey dipper, and toy train. Each trajectory selects up to 10 distinct objects from this collection. The original MOVi generator used Kubric, which lacked GPU parallelization. We therefore recreated the MOVi framework in Genesis to generate our large datasets with GPU parallelization, as CPU-only generation in Kubric would be impractical. Gravity acts downward with an acceleration of 9.81 m/s². Object density is 1,200 kg/m³. Initial vertical and angular velocities are zero. Objects interact with one another and with a fixed floor. The horizontal initialization region is a $2\times2$ box where objects start. We use a simulation step of 2 ms with ten substeps, corresponding to a physics substep of 0.2 ms. States are recorded every ten simulation steps. Each object is assigned a random shape.
Its initial conditions are randomized:
$x$ and $y$ coordinates within the $2\times2$ box,
height from $0.4$ to $0.8$\,m,
horizontal speeds along both axes from $0.3$ to $0.7$\,m/s,
and roll, pitch, and yaw angles from $-60^\circ$ to $60^\circ$ each. 
Following RigidFormer and HopNet,
we randomize restitution and friction between two discrete values:
$0.25$ or $0.5$ for restitution,
and $0.01$ or $0.1$ for friction.
Lower friction coefficients are generally more challenging,
as objects move more and collide more.
All randomized parameters were used as model inputs for all trained models (\ours and baselines).

\begin{figure}[H]
    \centering
    \includegraphics[width=\textwidth]{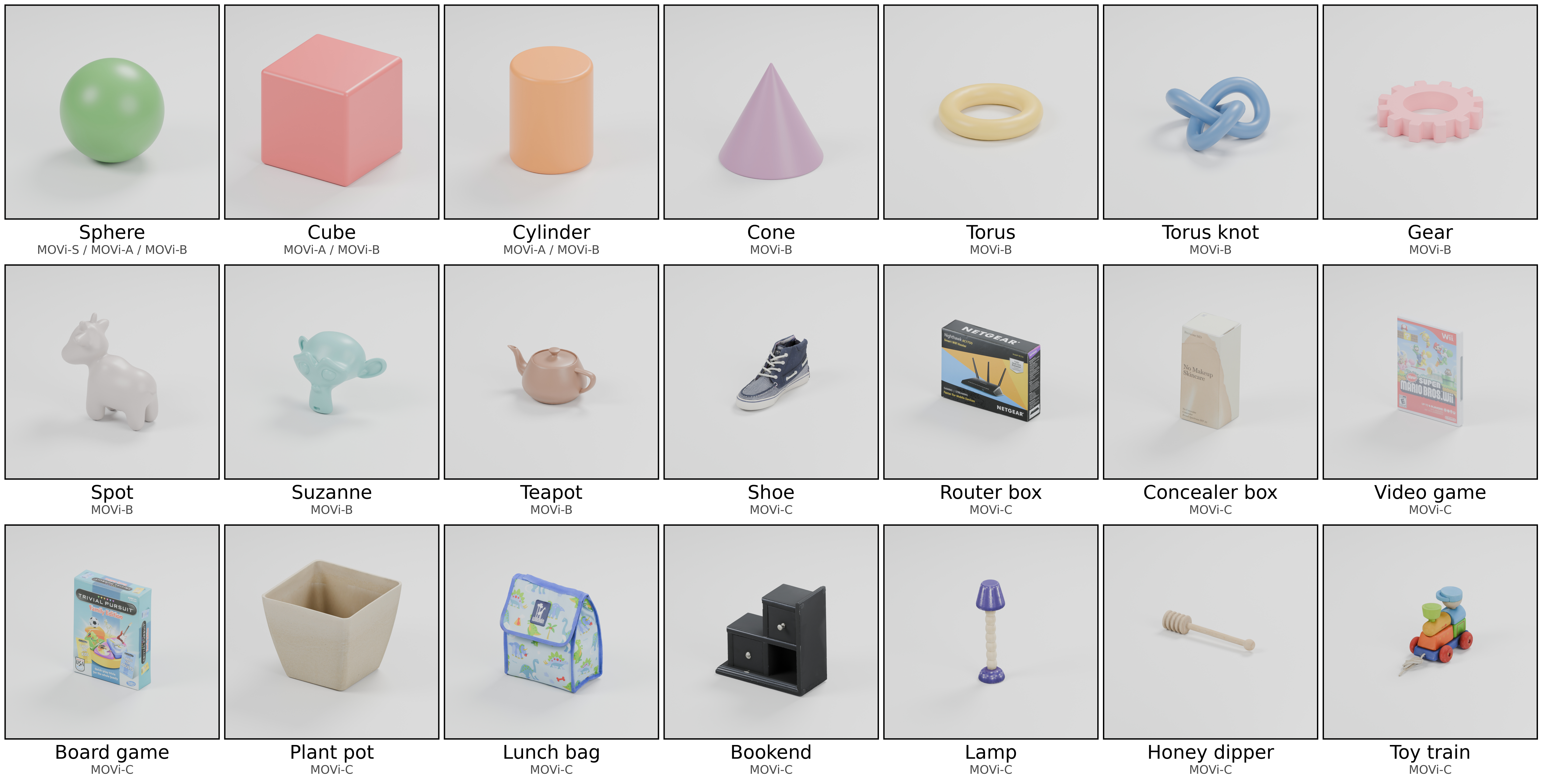}
    \caption{
    \textbf{Object geometries used in the four MOVi datasets.}
    The figure shows all 21 unique geometries.
    Labels below each object indicate the datasets in which it is used.
    MOVi-C objects retain their scanned textures.
    }
    \label{fig:supp_movi_all_objects}
\end{figure}

\subsection{Articulated-Body Datasets}
\label{sec:supp_articulated}
The Humanoid Robot dataset was generated using the SOMA humanoid model, which is represented by 23 separate rigid bodies. Each simulation happens for 2.67 seconds. We vary the robots' initial position on a $2\times2$ square region and its orientation ($-180^\circ$ to $180^\circ$),
the target speed from $0.5\times$ to $2\times$ the base speed of each motion style,
and the target direction from $-180^\circ$ to $180^\circ$.
Some motion styles are generally faster (running),
while others are limited to slower speeds (crawling). 
All randomized parameters are used as model inputs for all trained models (\ours and baselines).

\begin{figure}[H]
    \centering
    \includegraphics[width=0.25\textwidth]{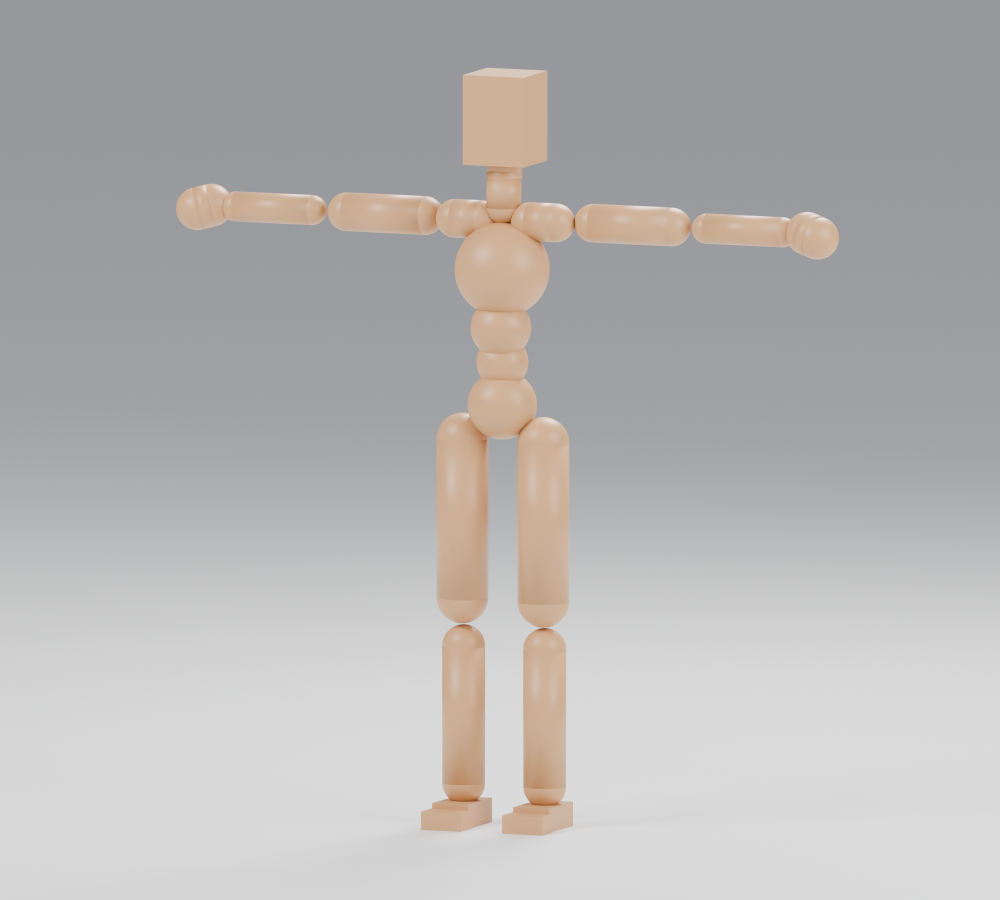}
    \caption{The SOMA23 humanoid model in its neutral pose.}
    \label{fig:supp_soma23}
\end{figure}

The robotic arm was a Franka Panda arm with a two-finger gripper controlled using RLBench. We generate trajectories using RLBench’s expert controller, which executes predefined waypoints and gripper actions. We record the poses of the robot and manipulated objects during execution. For each trajectory,
we randomized the initial $(x,y)$ positions and headings of the manipulated object and robot arm on a $1.6\times1.1$\,m tabletop.
Only heading was varied from $-180^\circ$ to $180^\circ$ among the three orientation angles because other orientations cannot be varied in such a case.
For the cabinet task,
the drawer to open was also a model input.
All randomized parameters are inputs for all models (\ours and baselines).
Some configurations placed the object beyond the arm's reach,
preventing task completion,
so we retained only successful simulations for training.
Each trajectory tracks 11 robot bodies (the base, seven arm links, gripper, and two fingers) and the manipulated-object bodies: four for the cabinet, window, fridge, and dishwasher, and two for the microwave, giving 15 or 13 tracked bodies in total.

\begin{figure}[H]
    \centering
    \includegraphics[width=0.7\textwidth]{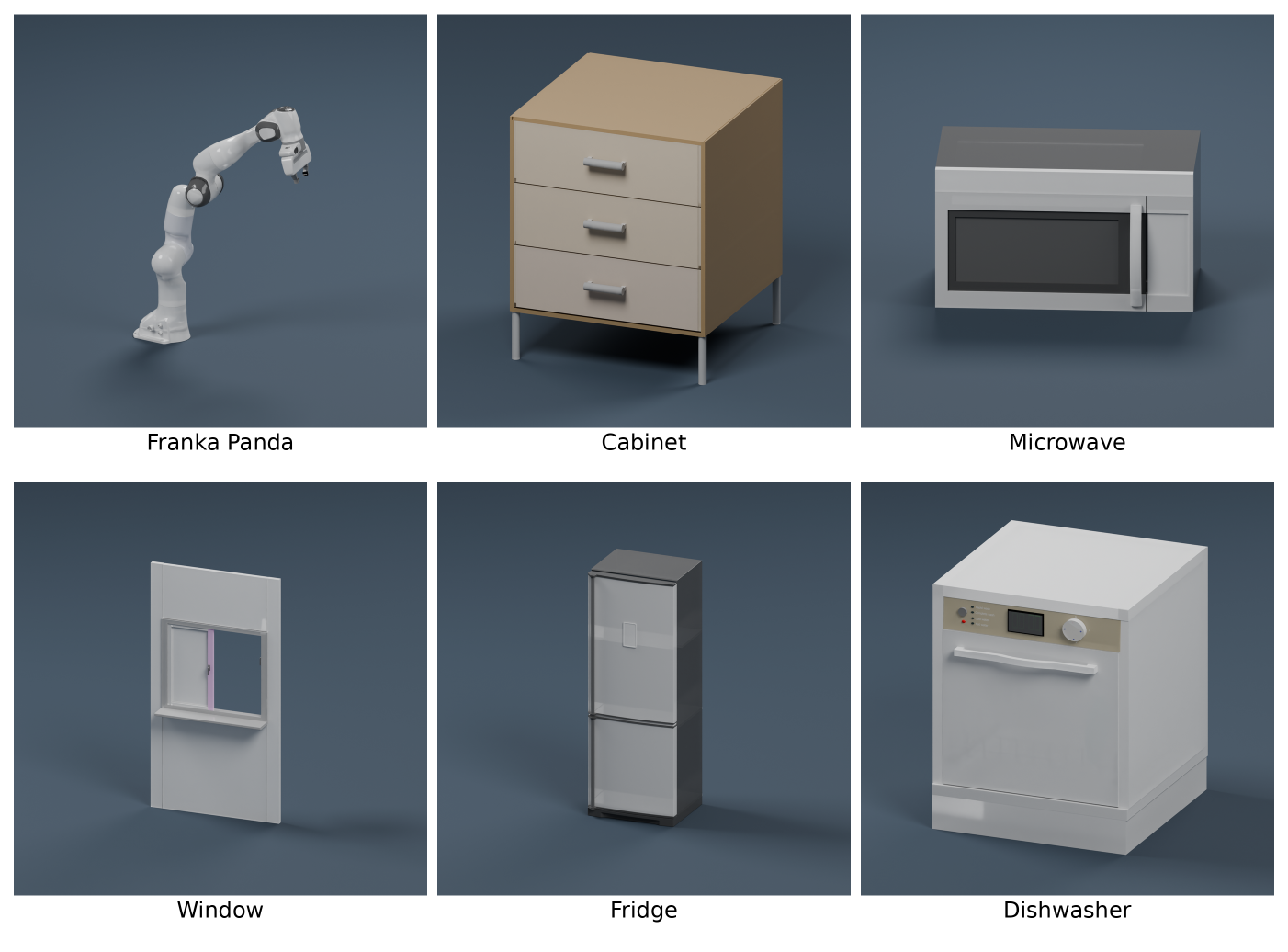}
    \caption{The Franka Panda robotic arm and the five objects used in the Robotic Arm dataset: a cabinet, microwave, window, fridge, and dishwasher. Relative sizes between the objects are not actual.}
    \label{fig:supp_robotic_arm_objects}
\end{figure}

\section{Implementation and Training Details}
\label{sec:supp_implementation}

\paragraph{Implementation}
We use eight Fourier frequency bands,
producing 17 time features.
The time-embedding MLP has dimensions $17\rightarrow256\rightarrow256$.
Each attention head has 32 dimensions,
and the feed-forward expansion ratio is 4.
Dropout is set to zero.

\paragraph{Optimization}
AdamW uses $\beta_1=0.9$,
$\beta_2=0.999$,
and $\epsilon=10^{-8}$.
We clip the global gradient norm to 1.0
and use BF16 mixed precision on supported GPUs.
No learning-rate warmup is used.

\paragraph{Learning-Rate Decay}
We log the training loss every 25 optimizer updates
and monitor the median of the latest 21 logged values.
The learning rate is halved when this median fails to improve by at least 1\% within the patience period,
with a minimum learning rate of $10^{-6}$.
The patience is 5,000 optimizer updates for MOVi-S,
10,000 for MOVi-A and MOVi-B,
and 20,000 for MOVi-C.

\paragraph{Validation and Checkpoints}
Validation is performed every 1,000 optimizer updates.
The latest checkpoint is saved at each validation and when training stops.
We also save a checkpoint whenever the validation loss improves
and select the checkpoint with the lowest validation loss for evaluation.

\section{Additional Baseline Comparisons}
\label{sec:supp_baselines}
The main paper includes the two strongest baselines for the MOVi datasets: HopNet and RigidFormer. Older or less closely related methods ~\cite{pfaff2021meshgraphnets,allen2023fignet,yu2023learning,chen2026physiformer,rubanova2024sdfsim,wang2026worldparticle} perform poorly on MOVi-style rigid body datasets and are not suitable primary baselines. Nonetheless, we include their results in this section for completeness. Several of these methods (MeshGraphNets, HCMT, PhysiFormer, and WorldParticle) were not designed for accurate and efficient rigid-body neural simulation. For example, WorldParticle targets unified simulation across diverse materials, while HCMT focuses on 2D flexible bodies. While these approaches have merits in their intended domains, they are not optimized for high-accuracy, high-efficiency rigid-body simulation. Therefore, the main paper uses RigidFormer and HopNet as the primary baselines for accuracy and efficiency in rigid-body neural simulation, as these are the latest and strongest rigid-body neural simulators. In this section, we report centroid position errors only, not orientation errors. Because most earlier methods do not enforce rigid shape matching and were not designed for rigid bodies, object orientation is not well-defined when severe deformation occurs, and severe deformation occurs most of the time. Here, the centroid is computed as the mean position of all mesh vertices or points.
\begin{table*}[h!]
\centering
\caption{
\textbf{Quantitative comparison on MOVi.}
}
\label{tab:all_movi}

\resizebox{\textwidth}{!}{%
\begin{tabular}{@{}l cccc cccc cccc cccc@{}}
\toprule
\multirow{2}{*}{\textbf{Model}} 
& \multicolumn{4}{c}{\textbf{MOVi-Sphere}}
& \multicolumn{4}{c}{\textbf{MOVi-A}}
& \multicolumn{4}{c}{\textbf{MOVi-B}}
& \multicolumn{4}{c}{\textbf{MOVi-C}} \\
\cmidrule(lr){2-5}
\cmidrule(lr){6-9}
\cmidrule(lr){10-13}
\cmidrule(lr){14-17}
 & 50 & 75 & 100 & Time (s)
 & 50 & 75 & 100 & Time (s)
 & 50 & 75 & 100 & Time (s)
 & 50 & 75 & 100 & Time (s) \\
\midrule
MeshGraphNets
& 0.0532 & 0.125  & 0.223  & 2.56
& 0.107  & 0.204  & 0.353  & 2.46
& 0.395  & 0.731  & 1.29   & 24.7
& 0.280  & 0.517  & 0.868  & 20.4 \\
FIGNet
& 0.0345 & 0.0766 & 0.134  & 11.8
& 0.130  & 0.266  & 0.452  & 28.2
& 0.135  & 0.286  & 0.488  & 189
& 0.183  & 0.365  & 0.617  & 148 \\
HCMT
& 0.116  & 0.281  & 0.511  & 1.77
& 0.235  & 0.502  & 0.874  & 1.94
& 0.228  & 0.492  & 0.880  & 17.5
& 0.316  & 0.671  & 1.15   & 13.8 \\
Physiformer
& 0.0574 & 0.150  & 0.241  & 52.0
& 0.0663 & 0.177  & 0.287  & 51.9
& 0.0798 & 0.208  & 0.338  & 52.2
& 0.174  & 0.334  & 0.485  & 52.0 \\
SDF-Sim
& 0.0583 & 0.129  & 0.230  & 1.62
& 0.119  & 0.233  & 0.378  & 1.66
& 0.137  & 0.271  & 0.459  & 2.31
& 0.173  & 0.326  & 0.542  & 1.86 \\
WorldParticle
& 0.0731 & 0.178  & 0.329  & 2.29
& 0.153  & 0.332  & 0.578  & 2.20
& 0.195  & 0.415  & 0.754  & 2.22
& 0.229  & 0.499  & 0.874  & 2.31 \\
\midrule
HopNet
& 0.0254 & 0.0618 & 0.105  & 51.7
& 0.0851 & 0.173  & 0.271  & 37.7
& 0.0942 & 0.180  & 0.284  & 260
& 0.121  & 0.230  & 0.361  & 335 \\
RigidFormer
& 0.0208 & 0.0494 & 0.0856 & 1.83
& 0.0813 & 0.163  & 0.257  & 1.76
& 0.0805 & 0.158  & 0.245  & 1.86
& 0.109  & 0.211  & 0.322  & 1.84 \\
\midrule
\ours (ours)
& \textbf{0.00236} & \textbf{0.00435} & \textbf{0.00901} & \textbf{0.00588}
& \textbf{0.00802} & \textbf{0.0140}  & \textbf{0.0278}  & \textbf{0.00576}
& \textbf{0.00953} & \textbf{0.0216}  & \textbf{0.0372}  & \textbf{0.00607}
& \textbf{0.0248}  & \textbf{0.0494}  & \textbf{0.0774}  & \textbf{0.00599} \\
\bottomrule
\end{tabular}%
}
\end{table*}

\section{Ablation Study}
\label{sec:supp_ablations}

\begin{figure}[H]
    \centering
    \includegraphics[width=0.7\linewidth]{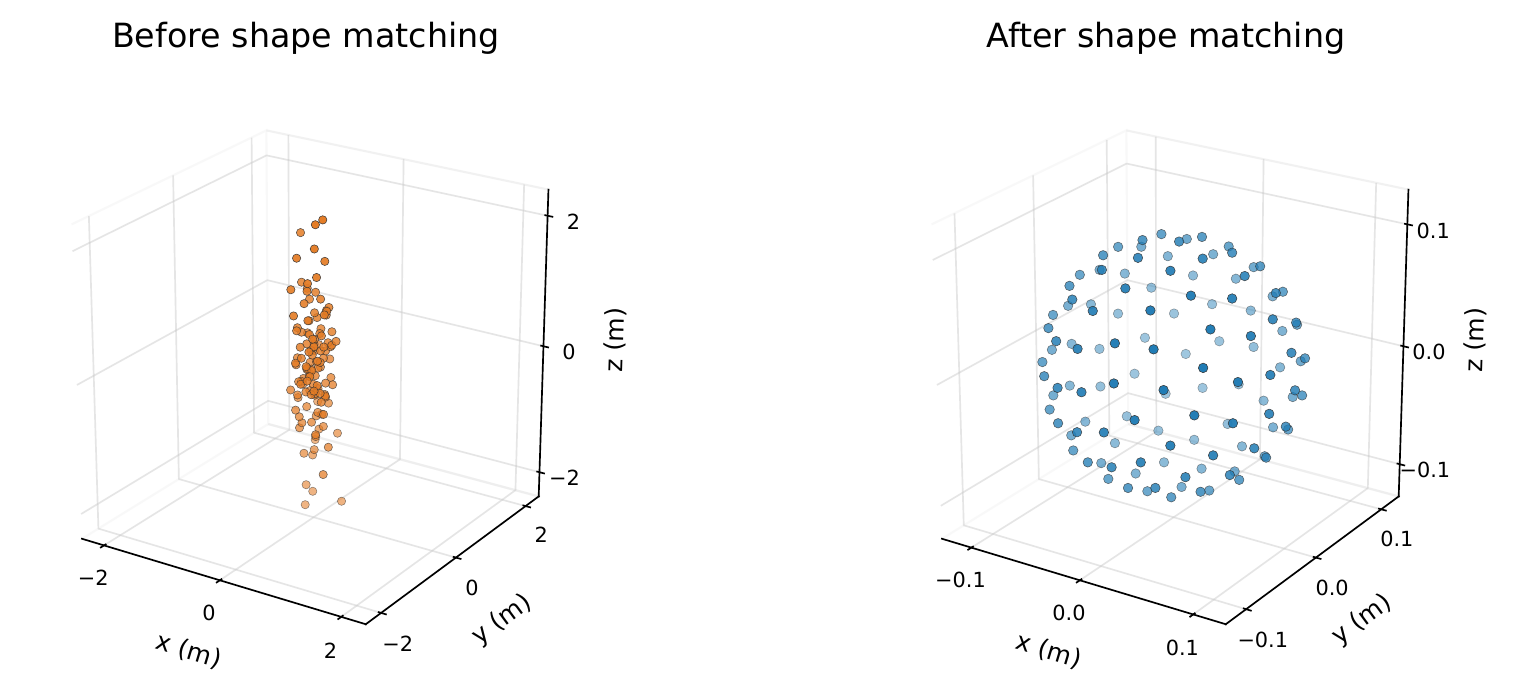}
    \caption{Predicted sphere point cloud before and after differentiable shape matching in Case~\texttt{B-DSM}. The intermediate prediction is severely elongated, while shape matching recovers a rigid sphere. The panels use different axis ranges for visibility.}
    \label{fig:supp_dsm_deformation}
\end{figure}

In Variant B-DSM, the intermediate point clouds before shape matching were typically severely elongated. On the test samples, sphere elongation had moderate correlations with centroid position error (0.49) and orientation error (0.56). These correlations do not establish causation, but suggest that elongation may contribute to the variant’s limited success. We therefore do not investigate this further, as direct pose prediction is simpler and more effective.

\section{Collision Analysis}
\label{sec:supp_collision}

We construct a controlled dataset of two identical cubes moving towards one another on a flat floor.
Each cube has a side length of $0.2$\,m and a mass of $9.6$\,kg.
Their initial positions are $(-0.69,-\delta/2,0.1)$\,m and $(0.69,\delta/2,0.1)$\,m,
with velocities $(3,0,0)$\,m/s and $(-3,0,0)$\,m/s, respectively.
Both cubes start with identity orientation and zero angular velocity. 
Only the lateral offset $\delta$ varies,
over $[-0.19,0.19]$\,m,
producing collisions with different degrees of overlap.
All other parameters remain fixed.
Gravity is $9.81$\,m/s$^2$,
and the friction coefficient is $0.01$ for both cubes and the floor.
The cubes first collide at approximately $t=0.2$\,s,
corresponding to frame 10.
We simulate each trajectory for $2$\,s,
with an internal time step of $0.4$\,ms,
and record states at $50$\,Hz.

\begin{figure}[H]
    \centering
    \includegraphics[width=0.8\linewidth]{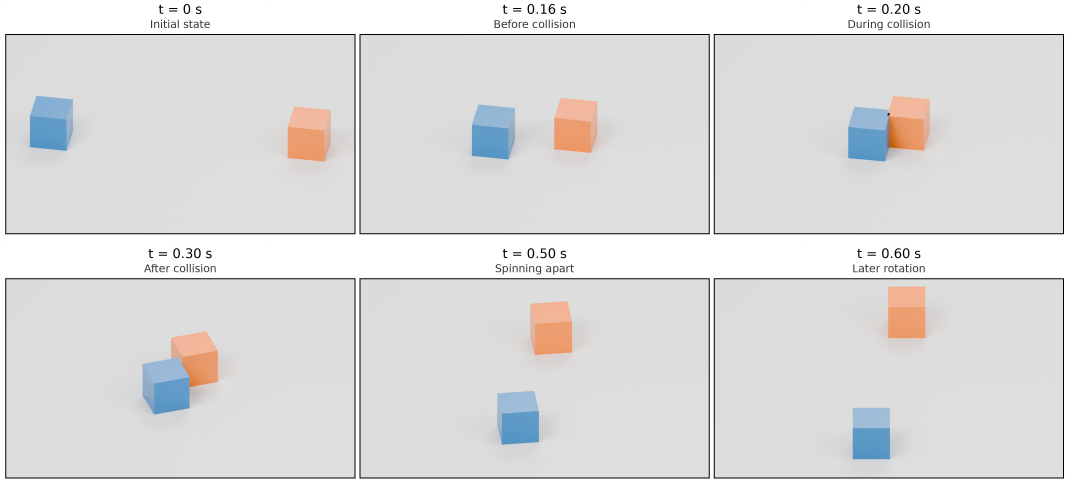}
    \caption{\textbf{Controlled two-cube collision.}
    Six snapshots show the cubes approaching, colliding, and separating.
    The lateral offset produces an off-center collision that causes the cubes to rotate.}
    \label{fig:supp_collision_snapshots}
\end{figure}

\section{Physical Consistency Analysis}
\label{sec:supp_physical_consistency}

\paragraph{Nonpenetration}
At each frame, we sum the intersection volumes between unordered object pairs and the volumes below the floor.
We sum over frames 2--100, multiply by the frame interval of $0.02$\,s, and average over trajectories.
The resulting integrated penetration volume is reported in cm$^3\cdot$s.

\paragraph{Horizontal Momentum Prediction Error}
For each object, we estimate horizontal velocity by fitting a straight line to its center-of-mass positions over the final 5 frames.
We apply the same procedure to the ground truth.
We multiply the velocity differences by the object's mass, sum the absolute errors across objects and the $x$ and $y$ directions, and average over trajectories.
Results are reported in kg$\cdot$m/s.

\begin{table}[H]
    \centering
    \caption{Comparison of PhysCast and RigidFormer on the MOVi datasets.}
    \label{tab:movi_results}
    \resizebox{0.67\columnwidth}{!}{%
    \begin{tabular}{lcccccc}
        \toprule
        & \multicolumn{3}{c}{Nonpenetration}
        & \multicolumn{2}{c}{Momentum Error} \\
        \cmidrule(lr){2-4}
        \cmidrule(lr){5-6}
        Dataset & Ground Truth & PhysCast & RigidFormer
        & PhysCast & RigidFormer \\
        \midrule
        MOVi-S & 1.97 & 14.1 & 266
               & 0.758 & 9.11 \\
        MOVi-A & 9.15 & 108 & 917
               & 2.68 & 18.3 \\
        MOVi-B & 268 & 394 & 1250
               & 1.41 & 8.73 \\
        MOVi-C & 300 & 457 & 763
               & 0.858 & 4.02 \\
        \bottomrule
    \end{tabular}%
    }
\end{table}

\paragraph{Articulated Joint Constraints}
For the humanoid, we measure the separation between joint anchors reconstructed from the parent and child poses.
For the robotic arm and manipulated objects, we measure how well the predicted bodies stay connected. For hinges, we measure gaps between joint anchors and misalignment of the hinge axes. For sliders, we measure sideways displacement from the sliding axis and unwanted relative rotation. For fixed connections, we measure errors in the required relative position and orientation. Allowed joint motion is not penalized. We average over connections, frames, and trajectories, reporting positional and angular violations in millimeters and degrees, respectively.

\begin{table}[H]
    \centering
    \caption{Comparison of PhysCast and RigidFormer on articulated-body datasets.}
    \label{tab:articulated_results}
    \resizebox{0.67\columnwidth}{!}{%
    \begin{tabular}{llccc}
        \toprule
        Dataset & Metric & Ground Truth & PhysCast & RigidFormer \\
        \midrule
        Humanoid Robot
        & Joint separation (mm)
        & 0.0941 & 1.94 & 42.4 \\
        \midrule
        Robotic Arm
        & Position violation (mm)
        & 0.239 & 0.789 & 101 \\
        Robotic Arm
        & Angular violation ($^\circ$)
        & 0.00558 & 0.263 & 33.4 \\
        \bottomrule
    \end{tabular}%
    }
\end{table}

\section{Variance across seeds}

\begin{table}[H]
\centering
\caption{
\textbf{Quantitative comparison on MOVi.}
Each cell reports centroid position RMSE (mm) / orientation RMSE ($^\circ$) as mean $\pm$ standard deviation at prediction horizons of 50, 75, and 100 frames, as well as the mean over all frames.
}
\label{tab:all_movi}
\resizebox{\textwidth}{!}{%
\begin{tabular}{@{}l cccc@{}}
\toprule
\textbf{Model} & \textbf{50} & \textbf{75} & \textbf{100} & \textbf{Mean} \\
\midrule
\multicolumn{5}{@{}l}{\textbf{MOVi-S}} \\
\midrule
RigidFormer~\cite{dou2026rigidformer}
& $20.8 \pm 1.04$ / $8.58 \pm 0.655$
& $49.4 \pm 3.34$ / $16.0 \pm 1.18$
& $85.6 \pm 7.11$ / $18.7 \pm 0.864$
& $36.4 \pm 2.05$ / $9.85 \pm 0.637$ \\
\ours (ours)
& $\mathbf{2.36 \pm 0.0825}$ / $\mathbf{0.485 \pm 0.00618}$
& $\mathbf{4.35 \pm 0.150}$ / $\mathbf{0.612 \pm 0.0148}$
& $\mathbf{9.01 \pm 0.465}$ / $\mathbf{1.08 \pm 0.0546}$
& $\mathbf{3.54 \pm 0.130}$ / $\mathbf{0.535 \pm 0.0123}$ \\
\midrule
\multicolumn{5}{@{}l}{\textbf{MOVi-A}} \\
\midrule
RigidFormer~\cite{dou2026rigidformer}
& $81.3 \pm 7.32$ / $14.6 \pm 1.39$
& $163 \pm 19.5$ / $23.6 \pm 2.29$
& $257 \pm 42.8$ / $30.1 \pm 1.75$
& $114 \pm 11.6$ / $16.2 \pm 1.41$ \\
\ours (ours)
& $\mathbf{8.02 \pm 1.04}$ / $\mathbf{1.00 \pm 0.0863}$
& $\mathbf{14.0 \pm 1.18}$ / $\mathbf{2.00 \pm 0.120}$
& $\mathbf{27.8 \pm 1.80}$ / $\mathbf{3.73 \pm 0.169}$
& $\mathbf{10.6 \pm 0.777}$ / $\mathbf{1.44 \pm 0.0753}$ \\
\midrule
\multicolumn{5}{@{}l}{\textbf{MOVi-B}} \\
\midrule
RigidFormer~\cite{dou2026rigidformer}
& $80.5 \pm 4.35$ / $14.5 \pm 1.00$
& $158 \pm 15.1$ / $20.4 \pm 1.40$
& $245 \pm 32.7$ / $25.2 \pm 1.08$
& $109 \pm 10.7$ / $14.9 \pm 0.852$ \\
\ours (ours)
& $\mathbf{9.53 \pm 1.26}$ / $\mathbf{1.91 \pm 0.177}$
& $\mathbf{21.6 \pm 2.30}$ / $\mathbf{4.49 \pm 0.331}$
& $\mathbf{37.2 \pm 3.68}$ / $\mathbf{7.16 \pm 0.449}$
& $\mathbf{14.9 \pm 1.60}$ / $\mathbf{2.95 \pm 0.219}$ \\
\midrule
\multicolumn{5}{@{}l}{\textbf{MOVi-C}} \\
\midrule
RigidFormer~\cite{dou2026rigidformer}
& $109 \pm 4.41$ / $19.4 \pm 0.174$
& $211 \pm 6.85$ / $23.0 \pm 0.316$
& $322 \pm 8.62$ / $26.1 \pm 0.413$
& $143 \pm 4.59$ / $17.9 \pm 0.187$ \\
\ours (ours)
& $\mathbf{24.8 \pm 0.121}$ / $\mathbf{7.53 \pm 0.261}$
& $\mathbf{49.4 \pm 0.183}$ / $\mathbf{9.55 \pm 0.188}$
& $\mathbf{77.4 \pm 0.415}$ / $\mathbf{11.2 \pm 0.125}$
& $\mathbf{33.5 \pm 0.0817}$ / $\mathbf{7.17 \pm 0.189}$ \\
\bottomrule
\end{tabular}%
}
\end{table}
\begin{table}[H]
\centering
\caption{
\textbf{Quantitative comparison on humanoid robot and robotic arm.}
Each cell reports centroid position RMSE (mm) / orientation RMSE ($^\circ$) as mean $\pm$ standard deviation at prediction horizons of 50, 75, and 100 frames, as well as the mean over all frames.
}
\label{tab:soma_cabinet}
\resizebox{\textwidth}{!}{%
\begin{tabular}{@{}l cccc@{}}
\toprule
\textbf{Model} & \textbf{50} & \textbf{75} & \textbf{100} & \textbf{Mean} \\
\midrule
\multicolumn{5}{@{}l}{\textbf{Humanoid Robot}} \\
\midrule
RigidFormer~\cite{dou2026rigidformer}
& $418 \pm 73.2$ / $31.1 \pm 1.34$
& $652 \pm 80.7$ / $30.6 \pm 1.66$
& $793 \pm 85.3$ / $37.8 \pm 1.01$
& $443 \pm 59.0$ / $29.4 \pm 1.57$ \\
\ours (ours)
& $\mathbf{1.70 \pm 0.0121}$ / $\mathbf{0.245 \pm 0.00321}$
& $\mathbf{1.83 \pm 0.0277}$ / $\mathbf{0.276 \pm 0.00205}$
& $\mathbf{3.55 \pm 0.0404}$ / $\mathbf{0.502 \pm 0.0134}$
& $\mathbf{1.91 \pm 0.0116}$ / $\mathbf{0.284 \pm 0.00691}$ \\
\midrule
\multicolumn{5}{@{}l}{\textbf{Robotic arm}} \\
\midrule
RigidFormer~\cite{dou2026rigidformer}
& $246 \pm 0.961$ / $77.3 \pm 7.35$
& $445 \pm 56.5$ / $92.5 \pm 0.209$
& $650 \pm 30.9$ / $99.9 \pm 2.77$
& $315 \pm 11.4$ / $70.4 \pm 1.96$ \\
\ours (ours)
& $\mathbf{0.574 \pm 0.177}$ / $\mathbf{0.265 \pm 0.0745}$
& $\mathbf{0.642 \pm 0.185}$ / $\mathbf{0.235 \pm 0.0617}$
& $\mathbf{0.741 \pm 0.203}$ / $\mathbf{0.371 \pm 0.101}$
& $\mathbf{0.570 \pm 0.169}$ / $\mathbf{0.271 \pm 0.0760}$ \\
\bottomrule
\end{tabular}%
}
\end{table}


\section{Further Qualitative Examples}
\label{sec:supp_qualitative}

We present additional qualitative comparisons of \ours,
RigidFormer, and the ground truth on MOVi-S, MOVi-A,
MOVi-B, MOVi-C, and the Robotic Arm dataset.

\begin{figure*}[htbp]
    \centering
    \includegraphics[width=0.9\textwidth]{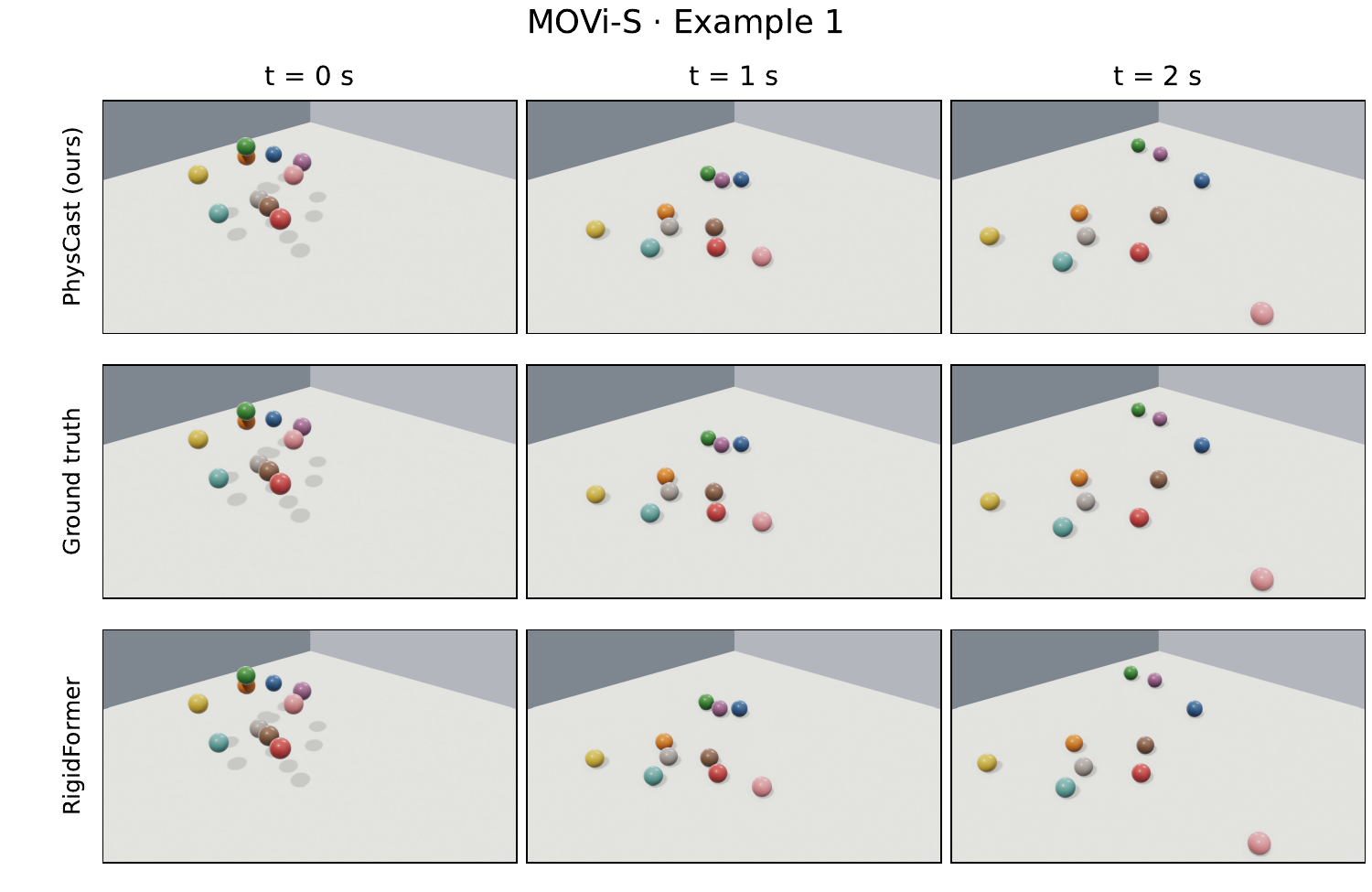}

    \vspace{2mm}

    \includegraphics[width=0.9\textwidth]{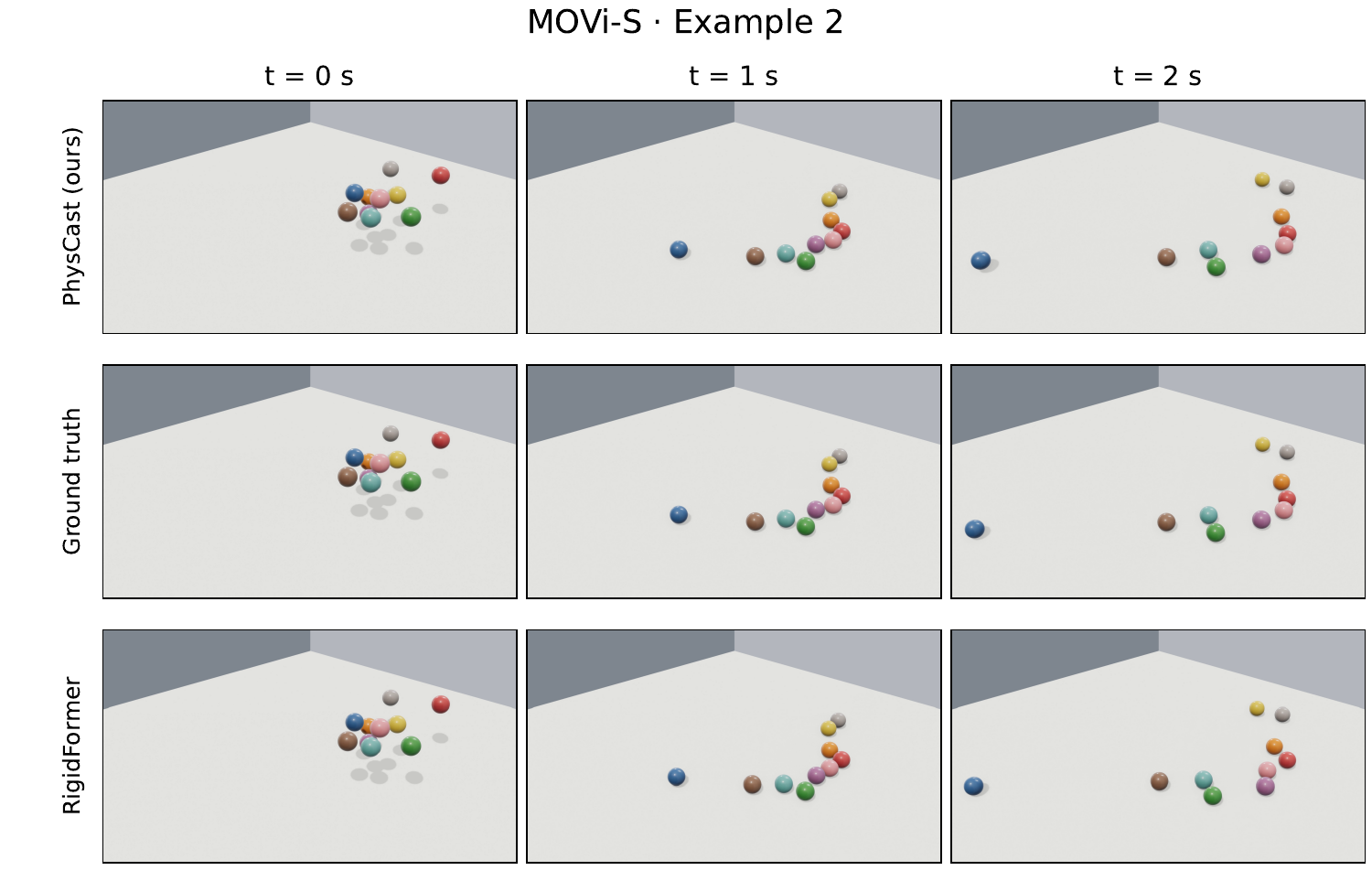}
    \caption{\textbf{Additional qualitative comparisons on MOVi-S.}}
    \label{fig:supp_movi_s}
\end{figure*}

\begin{figure*}[htbp]
    \centering
    \includegraphics[width=0.9\textwidth]{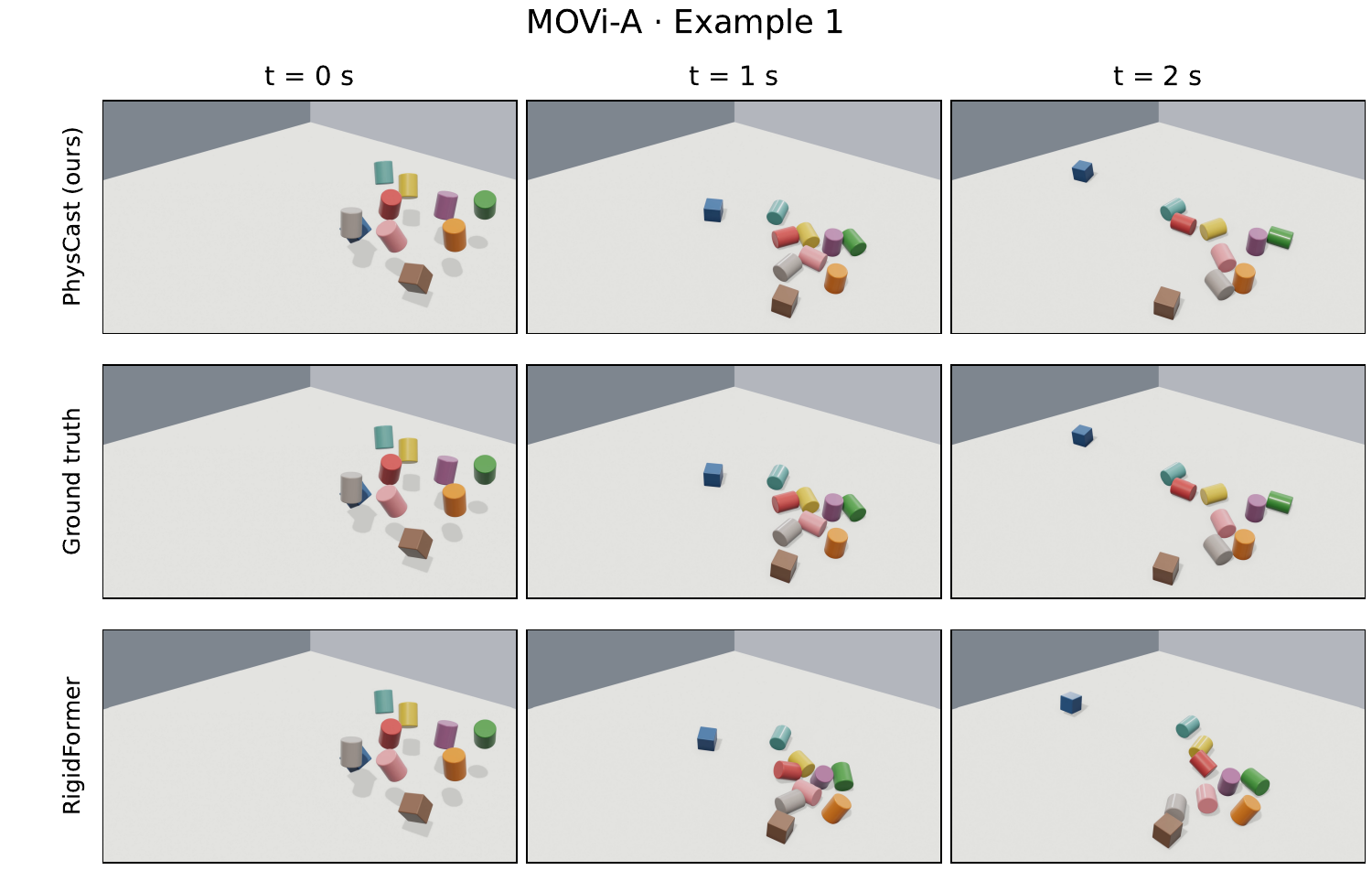}

    \vspace{2mm}

    \includegraphics[width=0.9\textwidth]{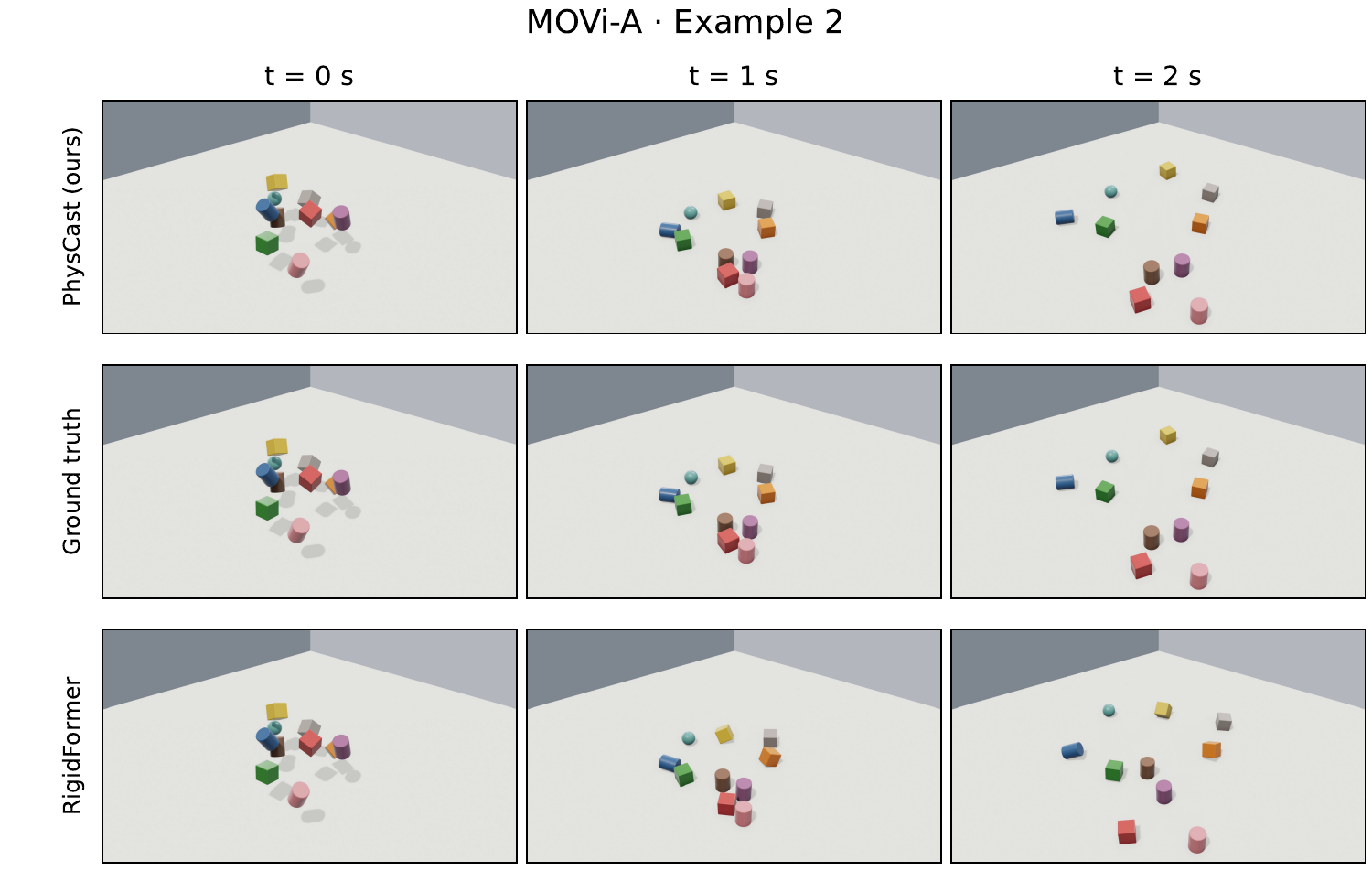}
    \caption{\textbf{Additional qualitative comparisons on MOVi-A.}}
    \label{fig:supp_movi_a}
\end{figure*}

\begin{figure*}[htbp]
    \centering
    \includegraphics[width=0.9\textwidth]{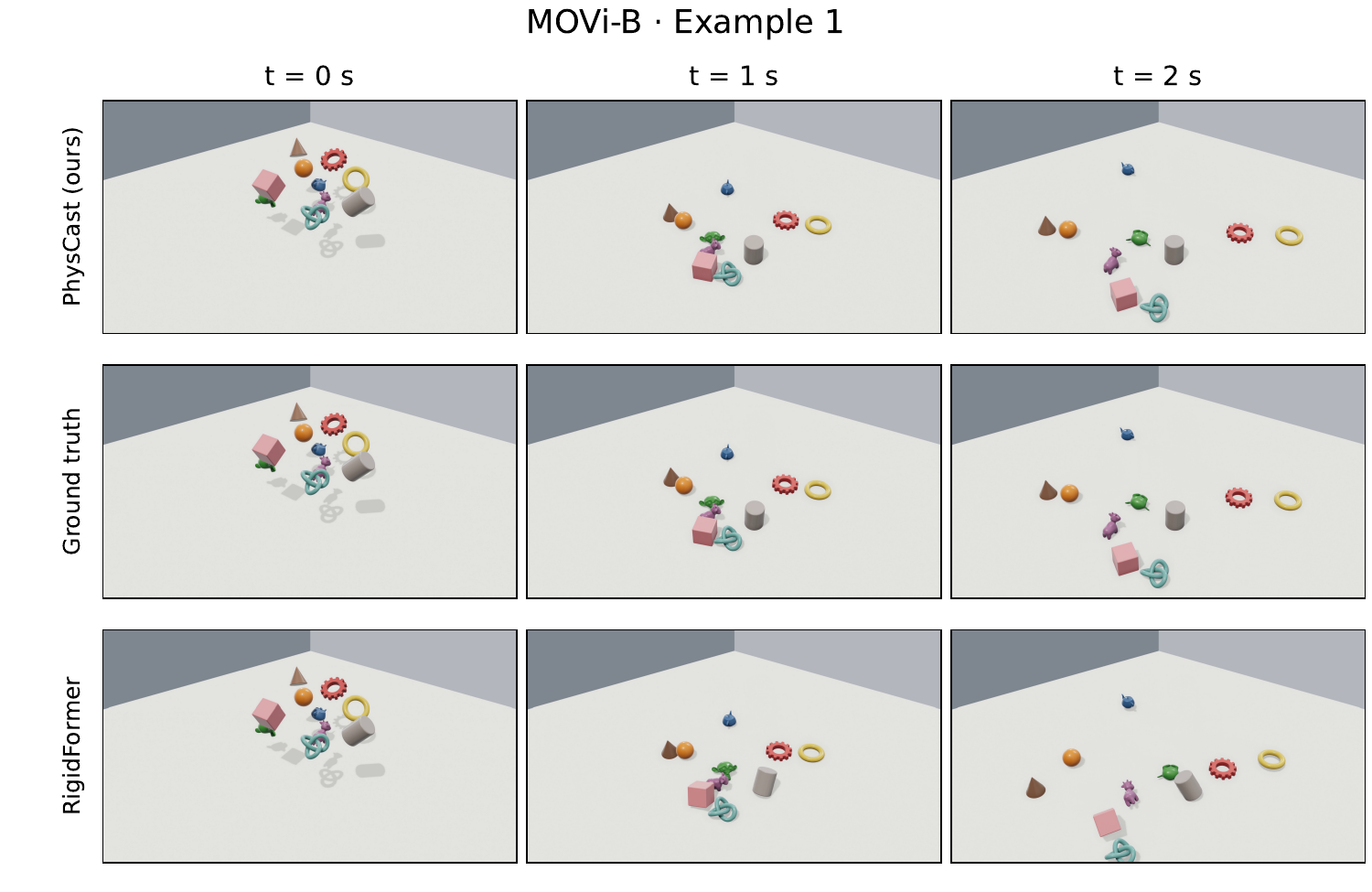}

    \vspace{2mm}

    \includegraphics[width=0.9\textwidth]{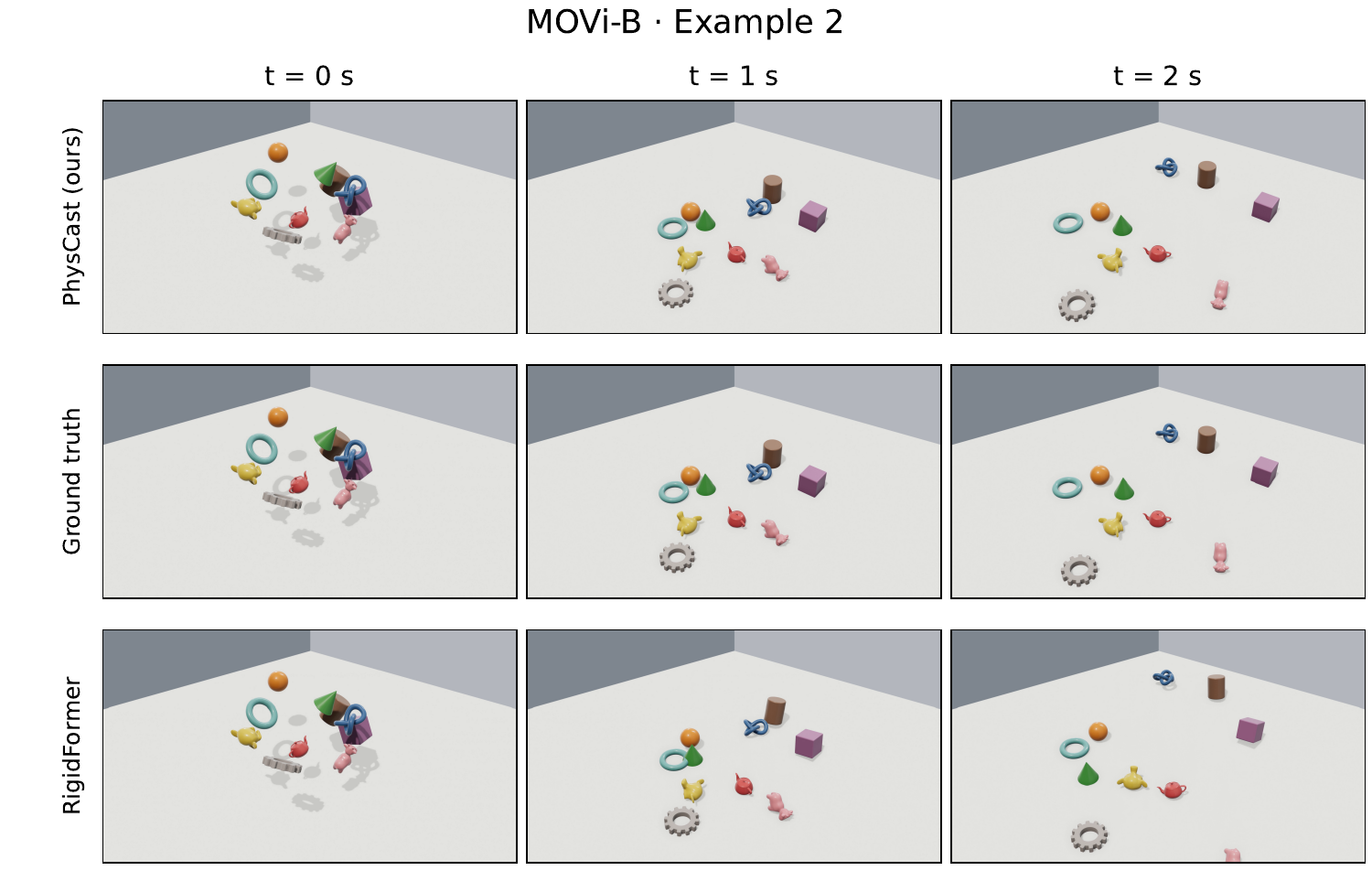}
    \caption{\textbf{Additional qualitative comparisons on MOVi-B.}}
    \label{fig:supp_movi_b}
\end{figure*}

\begin{figure*}[htbp]
    \centering
    \includegraphics[width=0.9\textwidth]{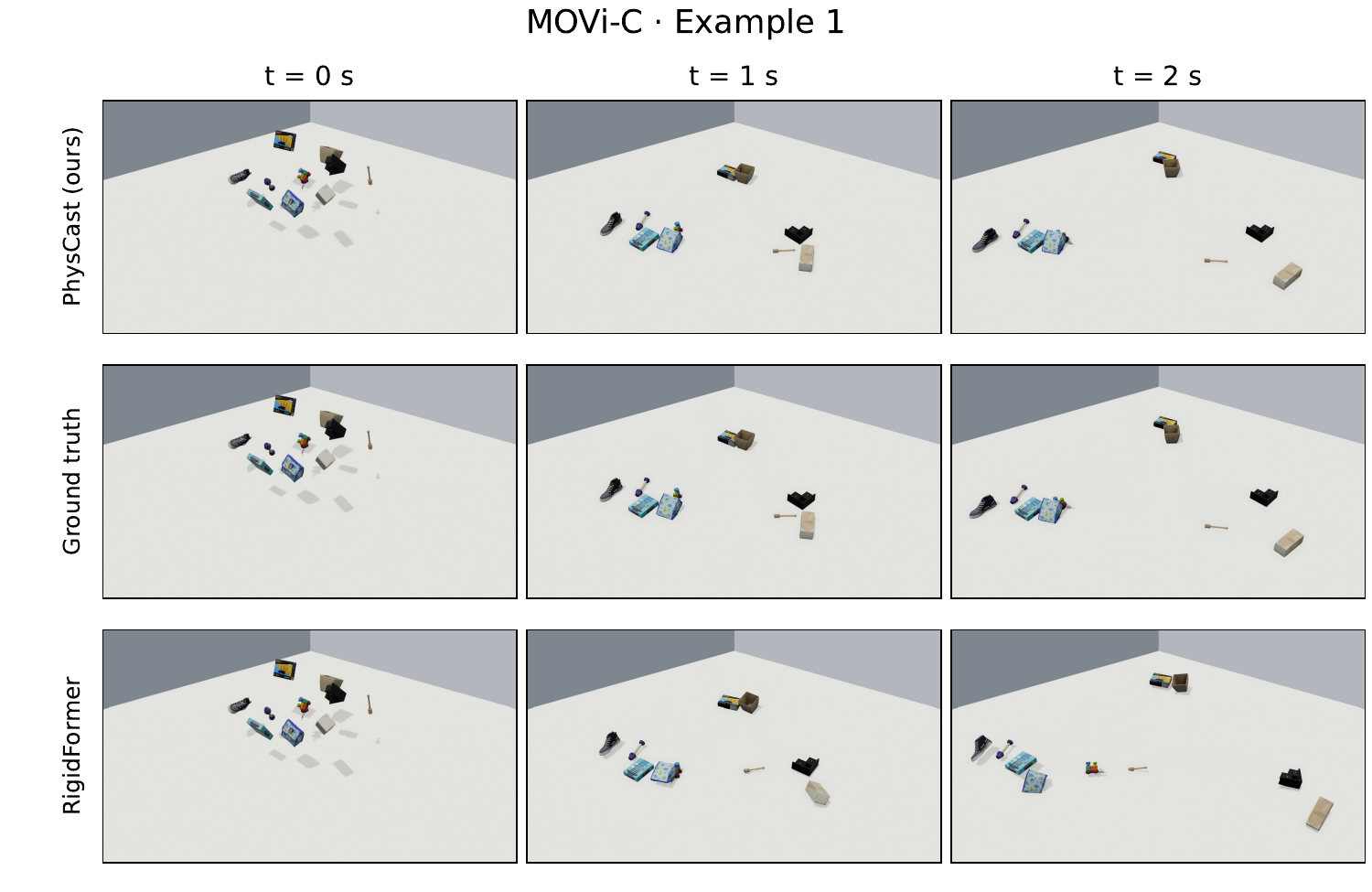}

    \vspace{2mm}

    \includegraphics[width=0.9\textwidth]{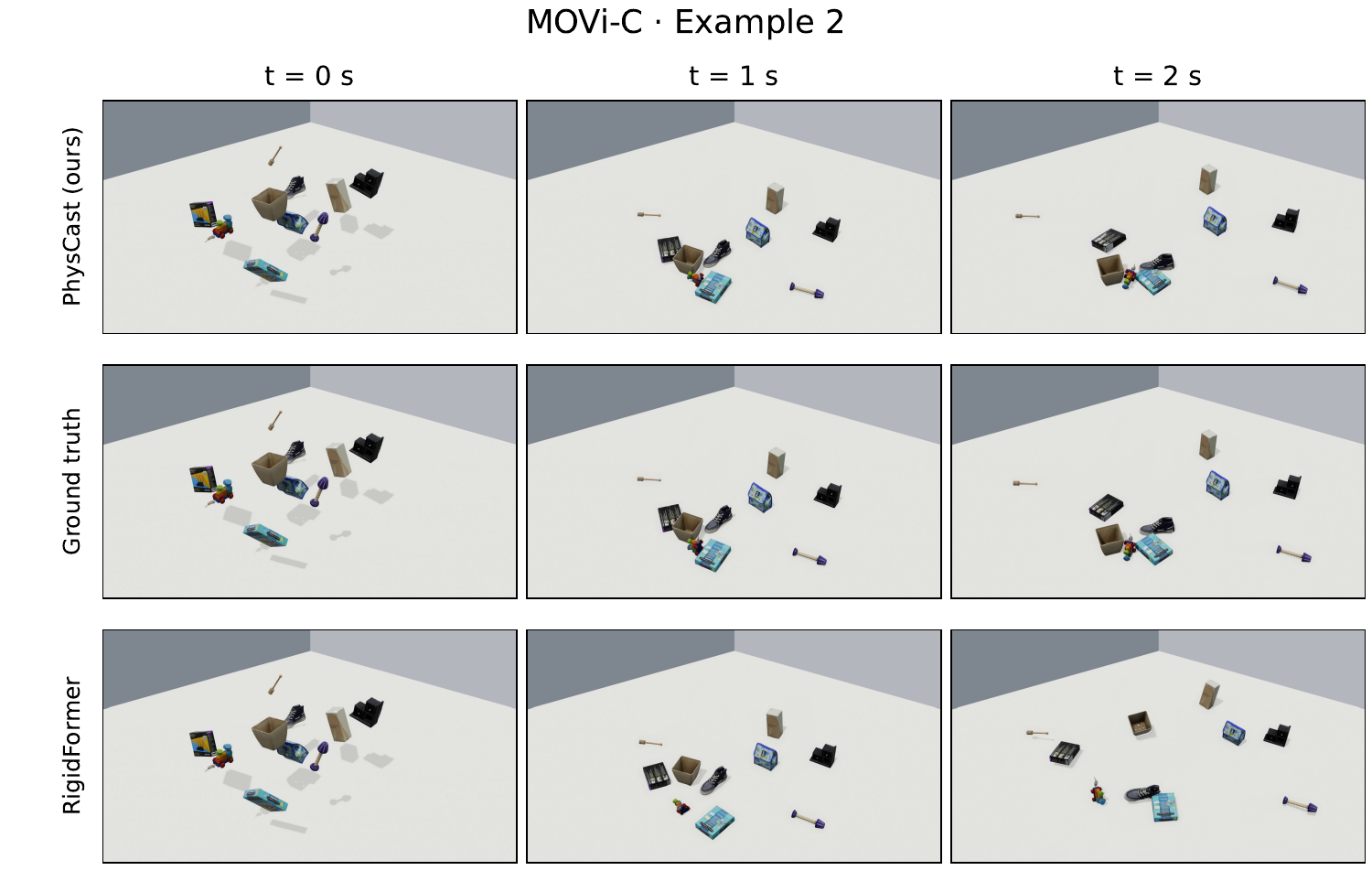}
    \caption{\textbf{Additional qualitative comparisons on MOVi-C.}}
    \label{fig:supp_movi_c}
\end{figure*}

\clearpage

\begin{figure*}[!t]
    \centering
    \includegraphics[width=\textwidth]{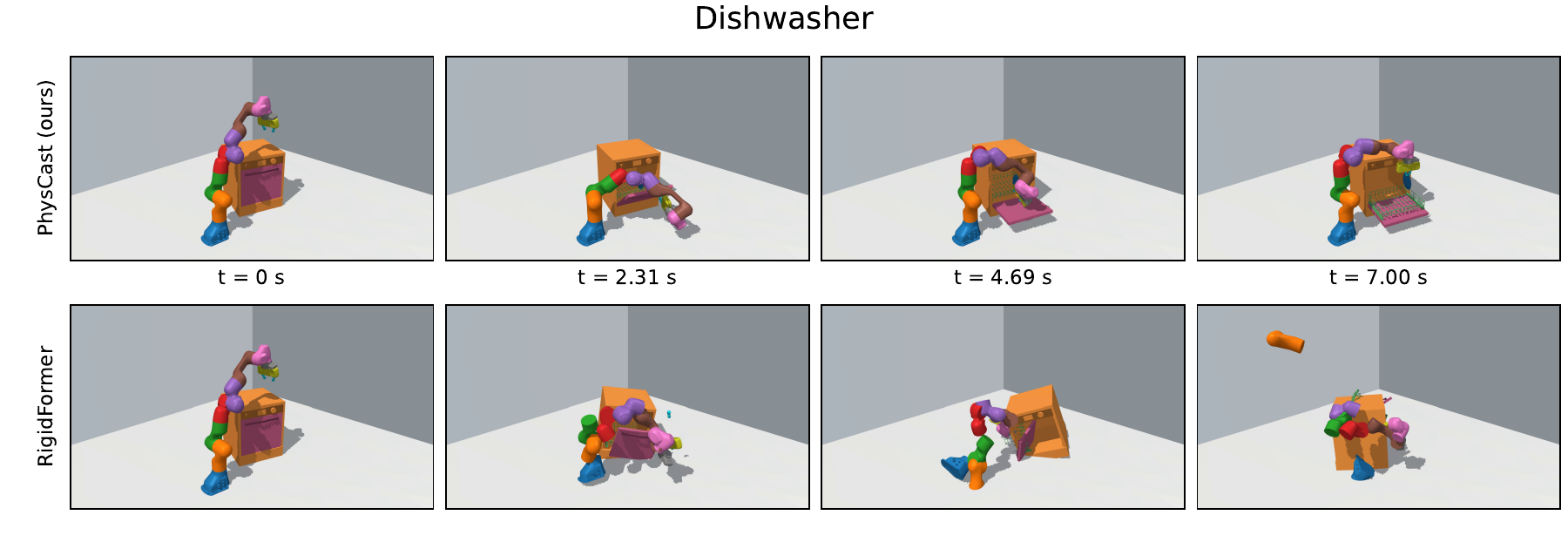}

    \vspace{2mm}

    \includegraphics[width=\textwidth]{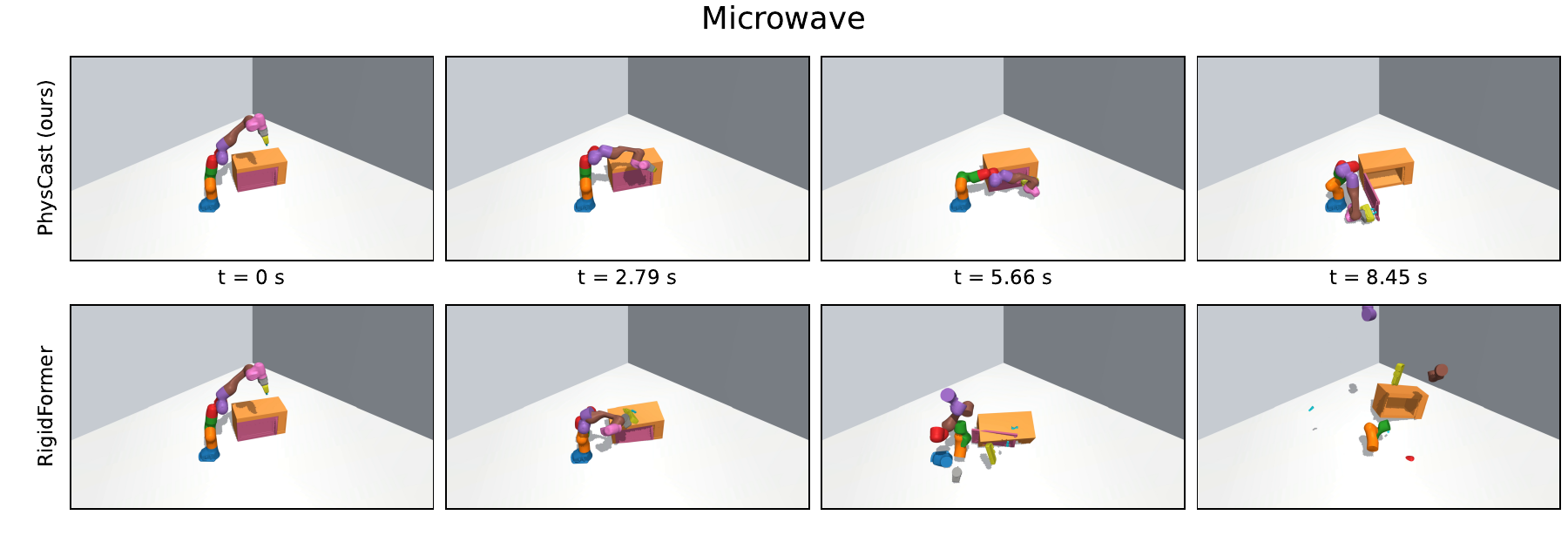}

    \caption{\textbf{Additional qualitative comparisons on Robotic Arm.}
    Examples of articulated object manipulation involving
    a dishwasher and a microwave.}
    \label{fig:supp_robotic_arm}
\end{figure*}

\clearpage

\end{document}